\documentclass[letterpaper]{article}
\usepackage{aaai2027}
\usepackage[hyphens]{url}
\usepackage{graphicx}
\usepackage{natbib}
\usepackage{caption}
\usepackage{algorithm}
\usepackage{algorithmic}

\usepackage{newfloat}
\usepackage{listings}
\DeclareCaptionStyle{ruled}{labelfont=normalfont,labelsep=colon,strut=off}
\floatstyle{ruled}
\newfloat{listing}{tb}{lst}{}
\floatname{listing}{Listing}

\usepackage{booktabs}

\title{Learning Multi-View Structured Prediction via Graph Proxy Networks}
\author{
	Yongquan Shi\textsuperscript{\rm 1},
	Yueyang Pi\textsuperscript{\rm 1},
	Weijun Huang\textsuperscript{\rm 1},
	Canyang Wang\textsuperscript{\rm 1},\\
	Jiayuan Wang\textsuperscript{\rm 1},
	Shide Du\textsuperscript{\rm 2},
	Shiping Wang\textsuperscript{\rm 1}\corresponding
}
\affiliations{
	\textsuperscript{\rm 1}College of Computer and Data Science, Fuzhou University, Fuzhou, China\\
	\textsuperscript{\rm 2}Department of Computing, The Hong Kong Polytechnic University, Hong Kong, China\\
	losparksayoji@outlook.com, piyueyangcc@163.com, weijunhuang22@gmail.com, wcanyang01@163.com,\\
	wwwangjiayuan@gmail.com, dushidems@gmail.com, shipingwangphd@163.com
}

\usepackage{subcaption}
\usepackage{amsmath}
\usepackage{amssymb}
\usepackage{color}
\usepackage{textcomp}

\usepackage{xspace}
\newcommand{\method}{$\operatorname{MNSP}$\xspace}

\usepackage{amsthm}
\newtheorem{theorem}{Theorem}
\newtheorem{lemma}{Lemma}
\newtheorem{proposition}{Proposition}

\usepackage[utf8]{inputenc}
\usepackage{multirow}
\usepackage[table]{xcolor}
\definecolor{best}{RGB}{236, 202, 212}
\definecolor{second}{RGB}{218, 234, 234}

\newcommand{\std}[1]{\,{\scriptsize\textpm\,#1}}

\makeatletter
\let\MNSPPackageError\PackageError
\renewcommand{\PackageError}[3]{%
  \def\MNSP@pkg{#1}\def\MNSP@aaai{aaai}%
  \ifx\MNSP@pkg\MNSP@aaai\PackageWarningNoLine{aaai}{#2}\else\MNSPPackageError{#1}{#2}{#3}\fi}
\makeatother

\usepackage{array}
\usepackage{enumitem}
\usepackage{fancyhdr}
\usepackage{etoc}
\etocdepthtag.toc{mtchapter}
\etocsettagdepth{mtchapter}{subsection}
\etocsettagdepth{mtappendix}{none}

\usepackage{hyperref}
\definecolor{cite_color}{HTML}{114083}
\definecolor{link_color}{RGB}{153,0,0}
\hypersetup{
  colorlinks=true,
  linkcolor=link_color,
  citecolor=cite_color,
  urlcolor=black,
  linktoc=section,
  bookmarksnumbered=true,
  pdftitle={Learning Multi-View Structured Prediction via Graph Proxy Networks},
  pdfauthor={Yongquan Shi, Yueyang Pi, Weijun Huang, Canyang Wang, Jiayuan Wang, Shide Du, Shiping Wang}
}

\usepackage[activate]{microtype}
\DeclareMicrotypeSet{mnsp-alltext-nott}
  {encoding={OT1,T1,T2A,LY1,OT4,QX,T5,TS1,EU1,EU2,TU}, family={rm*,sf*,ptm}}
\UseMicrotypeSet[expansion]{mnsp-alltext-nott}
\AtBeginDocument{\microtypesetup{activate=false}}
\DeclareCaptionStyle{ruled}{labelfont=bf,labelsep=space,strut=off}

\theoremstyle{plain}
\newtheorem{apptheorem}{Theorem}[section]
\newtheorem{appproposition}[apptheorem]{Proposition}
\newtheorem{applemma}[apptheorem]{Lemma}
\theoremstyle{remark}
\newtheorem{appremark}[apptheorem]{Remark}
\theoremstyle{plain}

\makeatletter
\newcommand{\MNSPAppendixLayout}{%
  \setlength{\textwidth}{5.5in}\setlength{\columnwidth}{\textwidth}%
  \setlength{\linewidth}{\textwidth}\setlength{\hsize}{\textwidth}%
  \setlength{\oddsidemargin}{0.5in}\setlength{\evensidemargin}{0.5in}%
  \setlength{\topmargin}{-0.625in}\setlength{\headheight}{12pt}%
  \setlength{\headsep}{25pt}\addtolength{\headsep}{0.25in}%
  \setlength{\footskip}{30pt}\setlength{\headwidth}{\textwidth}%
  \pagestyle{fancy}\fancyhf{}\fancyfoot[C]{\thepage}%
  \renewcommand{\headrulewidth}{0.4pt}%
  \renewcommand{\encodingdefault}{OT1}\renewcommand{\rmdefault}{ptm}%
  \renewcommand{\normalsize}{\@setfontsize\normalsize\@xpt{11}}%
  \renewcommand{\small}{\@setfontsize\small\@ixpt{10}}%
  \renewcommand{\footnotesize}{\@setfontsize\footnotesize\@ixpt{10}}%
  \renewcommand{\scriptsize}{\@setfontsize\scriptsize\@viipt{8}}%
  \renewcommand{\tiny}{\@setfontsize\tiny\@vipt{7}}%
  \renewcommand{\large}{\@setfontsize\large\@xiipt{14}}%
  \renewcommand{\Large}{\@setfontsize\Large\@xivpt{16}}%
  \renewcommand{\LARGE}{\@setfontsize\LARGE\@xviipt{20}}%
  \renewcommand{\huge}{\@setfontsize\huge\@xxpt{23}}%
  \renewcommand{\Huge}{\@setfontsize\Huge\@xxvpt{28}}%
  \normalfont\normalsize
  \setlength{\parindent}{0pt}\setlength{\parskip}{.5pc}%
  \setlength{\topsep}{4pt plus 1pt minus 2pt}\setlength{\partopsep}{1pt plus 0.5pt minus 0.5pt}%
  \setlength{\itemsep}{2pt plus 1pt minus 0.5pt}\setlength{\parsep}{2pt plus 1pt minus 0.5pt}%
  \setlength{\leftmargin}{3pc}\setlength{\leftmargini}{\leftmargin}\setlength{\leftmarginii}{2em}%
  \setlength{\leftmarginiii}{1.5em}\setlength{\leftmarginiv}{1.0em}\setlength{\leftmarginv}{.5em}%
  \def\@listi{\leftmargin\leftmargini}%
  \def\@listii{\leftmargin\leftmarginii\labelwidth\leftmarginii\advance\labelwidth-\labelsep
    \topsep 2pt plus 1pt minus 0.5pt\parsep 1pt plus 0.5pt minus 0.5pt\itemsep\parsep}%
  \def\@listiii{\leftmargin\leftmarginiii\labelwidth\leftmarginiii\advance\labelwidth-\labelsep
    \topsep 1pt plus 0.5pt minus 0.5pt\parsep\z@\partopsep 0.5pt plus 0pt minus 0.5pt\itemsep\topsep}%
  \renewcommand{\topfraction}{0.95}\renewcommand{\textfraction}{0.05}%
  \widowpenalty=10000 \clubpenalty=10000 \nonfrenchspacing
  \def\section{\@startsection{section}{1}{\z@}{-2.0ex plus -0.5ex minus -.2ex}%
    {1.5ex plus 0.3ex minus 0.2ex}{\large\scshape\raggedright}}%
  \def\subsection{\@startsection{subsection}{2}{\z@}{-1.8ex plus -0.5ex minus -.2ex}%
    {0.8ex plus .2ex}{\normalsize\scshape\raggedright}}%
  \def\subsubsection{\@startsection{subsubsection}{3}{\z@}{-1.5ex plus -0.5ex minus -.2ex}%
    {0.5ex plus .2ex}{\normalsize\scshape\raggedright}}%
  \def\paragraph{\@startsection{paragraph}{4}{\z@}{1.5ex plus 0.5ex minus .2ex}%
    {-1em}{\normalsize\bfseries}}%
  \setcitestyle{authoryear,round,citesep={;},aysep={,},yysep={;}}%
  \setcounter{secnumdepth}{3}%
  \numberwithin{equation}{section}%
  \let\theorem\apptheorem\let\endtheorem\endapptheorem
  \let\proposition\appproposition\let\endproposition\endappproposition
  \let\lemma\applemma\let\endlemma\endapplemma
  \let\remark\appremark\let\endremark\endappremark
  \microtypesetup{activate=true}%
  \etocdepthtag.toc{mtappendix}%
  \etocsettagdepth{mtchapter}{none}%
  \etocsettagdepth{mtappendix}{subsection}%
}
\makeatother

\begin{document}
\maketitle

\begin{abstract}
	Multi-view learning aims to derive comprehensive instance representations by exploiting complementarity and consistency across views or modalities.
	However, the inherent heterogeneity of multi-view data often makes it highly challenging for models to learn coherent patterns, thereby undermining prediction reliability.
	Existing methods typically impose conditional independence assumptions when modeling both sample- and view-level marginal distributions, which can yield predictions that are locally plausible yet globally inconsistent.
	In this work, we make an attempt to formulate multi-view learning as a structured prediction problem, building upon pairwise conditional random fields.
	Our formulation jointly models intra- and inter-view output dependencies, ensuring globally consistent predictions in the multi-view space.
	Learning such a model is nontrivial, however, as it involves optimizing a maximin game with high-cost inference.
	Inspired by the intrinsic connection between joint and marginal distributions in Markov networks, we propose to learn a proxy problem that approximates the optimization objective, enabling efficient derivation of a near-optimal solution by directly learning networks on graphs.
	Extensive evaluations across diverse real-world multi-view scenarios demonstrate that our method outperforms the baselines by a large margin.

\end{abstract}

\begin{links}
	\link{Code}{https://github.com/LosparkSayoji/MNSP}
\end{links}

\section{Introduction}

Real-world entities are often observed through multiple complementary views or modalities. This setting is ubiquitous in multi-camera perception for autonomous driving \citep{wang2024driving}, text--video retrieval in multimedia applications \citep{jin2024mv}, and multi-omics profiling for AI-driven drug discovery \citep{ouyang2024ai}. However, variations in data distributions, semantics, and relational structures across sources introduce substantial heterogeneity, making it difficult to learn coherent patterns across views. Existing methods address this challenge through cross-view representation alignment \citep{ding2026incomplete, zhou2026hierarchical}, information fusion \citep{han2022multimodal, xu2023progressive, lu2024towards}, view reliability estimation \citep{han2022trusted, huang2025trusted}, and the disentanglement of cross-view consistency and complementarity \citep{wen2026disentangling}. More recently, graph-based approaches have emerged to capture relational structures in heterogeneous multi-view data \citep{lu2025where, Lai_Li_Wang_Wang_2026, huang2026multi, wang2026cross}.

\begin{figure}[!t]
	\centering
	\includegraphics[width=0.98\linewidth]{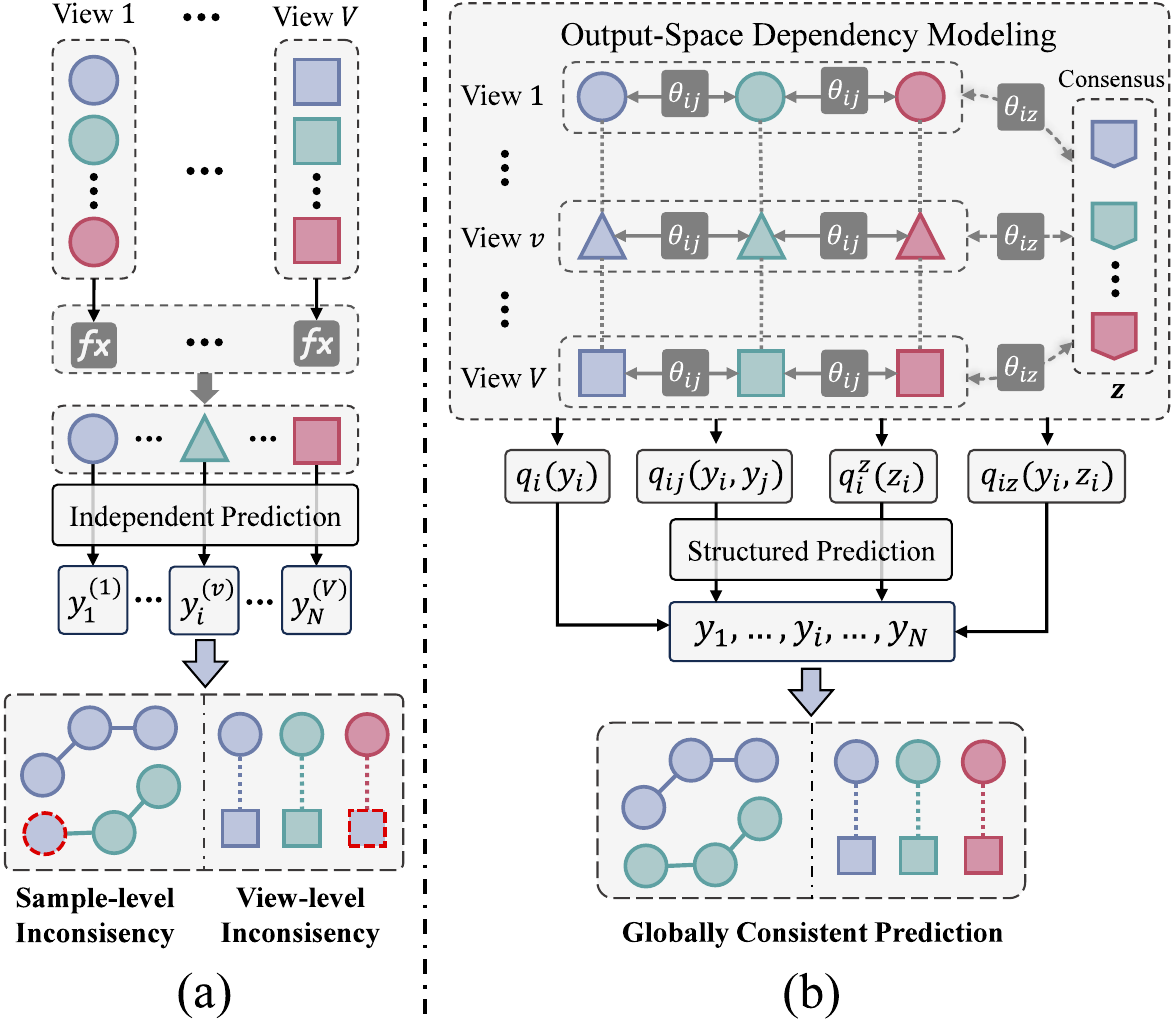}
	\caption{Motivation and overview of \method. (a) Independent prediction may cause sample- and view-level inconsistencies. (b) \method jointly models intra- and inter-view dependencies to produce globally consistent predictions.}
	\label{fig:intro}
\end{figure}

Despite their effectiveness, these approaches focus primarily on input-side representations and relations, largely overlooking structural dependencies among output variables. They typically factorize the predictive distribution across samples and views under conditional independence assumptions, thus modeling sample- and view-level marginals in isolation. This factorization can yield predictions that are locally plausible yet globally inconsistent. Within a view, strongly dependent samples may receive individually plausible labels whose joint assignment violates their structural relationship; across views, the same sample may receive conflicting predictions. Figure~\ref{fig:intro}(a) illustrates both sample- and view-level inconsistencies. Because these inconsistencies originate from the factorized output model, input-side processing alone cannot fully resolve them, compromising predictive reliability.
This limitation is evident in the toy example in Figure~\ref{fig:toy_example}.\footnote{More toy examples and discussion are in \hyperref[app:toy_examples]{Appendix~E.1}.}
Yet, despite its importance for coherent and reliable prediction, structured prediction remains largely underexplored in multi-view learning.

\begin{figure}[t]
	\centering

	\begin{subfigure}[t]{0.23\linewidth}
		\centering
		\includegraphics[width=\linewidth]{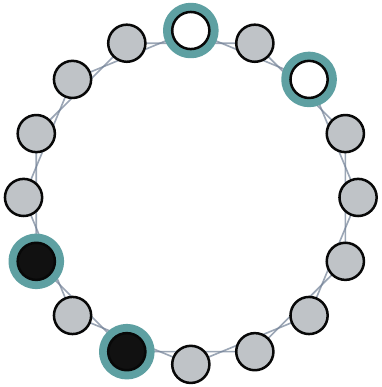}
		\caption{View 1}
		\label{fig:view1}
	\end{subfigure}
	\hfill
	\begin{subfigure}[t]{0.23\linewidth}
		\centering
		\includegraphics[width=\linewidth]{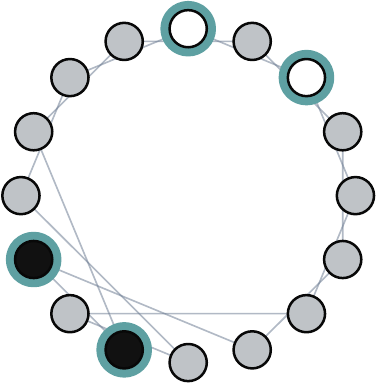}
		\caption{View 2}
		\label{fig:view2}
	\end{subfigure}
	\hfill
	\begin{subfigure}[t]{0.23\linewidth}
		\centering
		\includegraphics[width=\linewidth]{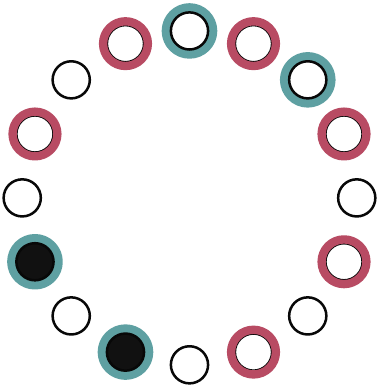}
		\caption{Unary}
		\label{fig:non_sp}
	\end{subfigure}
	\hfill
	\begin{subfigure}[t]{0.23\linewidth}
		\centering
		\includegraphics[width=\linewidth]{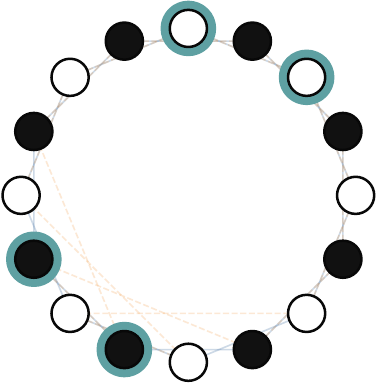}
		\caption{\method}
		\label{fig:mnsp}
	\end{subfigure}

	\caption{
		Classification results on a non-attributed and partially labeled multi-view cyclic grid.
		The task is to estimate $p(\mathbf{y}_U \mid \mathbf{y}_L)$, where the known labels $\mathbf{y}_L$ are highlighted in \textcolor[HTML]{5EA0A2}{green} and the unknown labels $\mathbf{y}_U$ are colored in gray.
		(\subref{fig:view1})--(\subref{fig:view2}) Two input views.
		(\subref{fig:non_sp})--(\subref{fig:mnsp})
		\textcolor[HTML]{B84B63}{Red} highlights the incorrect predictions made by each algorithm.
		The unstructured multi-view method (Unary) fails to make an informative prediction, while our \method perfectly predicts all labels.
	}
	\label{fig:toy_example}
\end{figure}

In this work, we introduce \textbf{M}ulti-view \textbf{N}eural \textbf{S}tructured \textbf{P}rediction (\method), which is, to our knowledge, the first framework to cast multi-view learning as a structured prediction problem.
At its core, \method builds on pairwise conditional random fields (CRFs), a canonical class of probabilistic graphical models that assess the compatibility of global label configurations through energy functions.
A natural approach is to build view-specific CRFs.
While effective at capturing label dependencies among samples, this strategy does not explicitly account for cross-view structure.
We therefore introduce consensus nodes and construct sample-wise cross-view ego-nets to explicitly capture cross-view label dependencies.
Based on this design, we derive a unified CRF framework that jointly models intra- and inter-view dependencies, enabling collective multi-view label prediction in a principled manner, as illustrated in Figure~\ref{fig:intro}(b).
However, directly learning this model via maximum likelihood is generally nontrivial, since it involves a maximin optimization problem with expensive inference and challenging convergence behavior.
To make learning tractable, we further exploit the intrinsic connection between joint and marginal distributions in Markov networks, and derive an approximate proxy objective for the original problem.
With this proxy, we can derive a near-optimal solution by training simple networks on graphs, enabling efficient training and inference for multi-view structured prediction.
Our main contributions are summarized below:
\begin{itemize}
	\item We formulate multi-view learning as a structured prediction problem and derive a unified objective that jointly models intra- and inter-view label dependencies.

	\item We propose to solve a proxy for the original maximum-likelihood problem, bypassing the costly maximin game while efficiently yielding near-optimal solutions.

	\item Extensive experiments across diverse real-world multi-view scenarios demonstrate the effectiveness of \method.
\end{itemize}

\section{Related Work}

Multi-view learning integrates heterogeneous views through view weighting \citep{nie2017multi,huang2021embedding}, shared subspaces \citep{yang2019adaptive,xie2018hyper,zhang2026anchor},  and deep encoders \citep{xu2020deep,xu2023progressive}. More recently, graph-based methods have emerged to model sample-view relations \citep{li2020co,chen2023joint,shi2025information} and fine-grained cross-view interactions \citep{lu2024towards,lu2025where,Lai_Li_Wang_Wang_2026}. However, these approaches remain input-centric, largely ignoring output dependencies and risking globally inconsistent predictions.
Structured prediction, particularly CRFs \citep{lafferty2001conditional,peng2009conditional,do2010neural}, models interdependent outputs, but exact learning is often intractable due to the partition function. Alternatives include maximin games \citep{sutton2012an}, likelihood bounds \citep{sutton2009piecewise}, and tractable proxy objectives \citep{qu2021neural,jia2023modeling,liu2023structured,corro2025bregman}, the direction we follow. See \hyperref[app:related_work]{Appendix~F} for details.

\section{Methodology}
\subsection{Problem Formulation}
In this paper, we focus on multi-view classification, a fundamental problem in multi-view learning that provides a natural setting for structured prediction.
Given multi-view data $\mathcal{X}=\{\mathbf{X}^{(v)}\}_{v=1}^{V}$ with $N$ samples and labels $\mathbf{y}^{*}$, the goal is to learn a probabilistic model $p_{\theta}(\mathbf{y}^{*} \mid \mathcal{X})$ from the observed labels and use it to infer the unknown ones.
A broad family of existing methods follows the pipeline
\begin{equation}\label{general_framework}
	\!\! p_{\theta}\left(\mathbf{y}^{*}\mid \mathcal{X}\right)
	=
	g_{\theta}
	\left(
	\mathcal{F}
	\left(
	f_{\theta_1}(\mathbf{X}^{(1)}),
	\dots,
	f_{\theta_V}(\mathbf{X}^{(V)})
	\right)
	\right),
\end{equation}
where $f_{\theta_v}(\cdot)$ denotes a view-specific encoder, $\mathcal{F}(\cdot)$ fuses the view-specific representations, and $g_{\theta}(\cdot)$ maps the fused representation to label distributions.
In its standard form, this framework assumes that sample labels are conditionally independent given $\mathcal{X}$.
Consequently, the joint label distribution factorizes into sample-wise marginal distributions:
\begin{equation}\label{independent_factorization}
	p_{\theta}\left(\mathbf{y}^{*} \mid \mathcal{X}\right)
	=
	\prod_{i=1}^{N}
	p_{\theta}
	\left(
	y_i^{*}\mid \mathcal{X}
	\right).
\end{equation}
Each marginal $p_{\theta}(y_i^{*}\mid \mathcal{X})$ is typically modeled as a categorical distribution over candidate labels, parameterized by a linear classifier followed by softmax.
This formulation is flexible, as powerful encoders $f_{\theta_v}$ and expressive fusion functions $\mathcal{F}$ can be used to learn high-capacity sample representations.
It is also computationally convenient: due to the factorization in Eq.~\eqref{independent_factorization}, training reduces to sample-wise classification losses, and inference can be performed independently for each sample.
However, the factorization in Eq.~\eqref{independent_factorization} reduces label prediction to independent marginal estimation, preventing the model from explicitly exploiting structural dependencies among samples. As a result, predictions rely primarily on local evidence and lack a principled mechanism to use neighboring samples for correcting inaccurate marginals, potentially yielding locally confident yet globally inconsistent outputs. Moreover, without explicit cross-view label dependencies, different views may provide conflicting predictive evidence for the same sample:
\begin{equation}\label{view_inconsistency}
	\arg\max_{y_i}
	p_{\theta}^{(v)}
	(y_i\mid\mathbf{X}^{(v)})
	\neq
	\arg\max_{y_i}
	p_{\theta}^{(u)}
	(y_i\mid\mathbf{X}^{(u)}),
\end{equation}
where $v \neq u$ and $p_{\theta}^{(v)}$ denotes the label distribution conditioned on view $v$.
Together, these limitations undermine the reliability of multi-view prediction.

\subsection{Multi-view Structured Prediction}
Unlike independent classifiers that predict each label separately, structured prediction models the joint distribution over the entire label configuration.
CRFs are classical probabilistic graphical models for this purpose.
A common formulation is the pairwise CRF, which defines the label distribution as
\begin{equation}\label{pairwise_crf}
	\begin{aligned}
		p_{\theta}(\mathbf{y}\mid \mathbf{X}, {E})
		&=
		\frac{1}{Z_{\theta}(\mathbf{X},{E})}
		\exp
		\Big\{
		\sum_{i\in \mathcal{V}}
		{\theta}_i(y_i,\mathbf{X}, E)  \\
		&+
		\sum_{(i,j)\in {E}}
		{\theta}_{ij}(y_i,y_j,\mathbf{X}, E)
		\Big\}.
	\end{aligned}
\end{equation}
Here, $\mathcal{V}$ and $E$ denote the node set and edge set, respectively, $\mathbf{X}$ denotes the node feature matrix, and $Z_{\theta}(\mathbf{X},E)$ is the partition function.
The node potential $\theta_i(y_i,\mathbf{X},E)$ assigns a scalar score to the compatibility between node $i$ and label $y_i$, while the edge potential $\theta_{ij}(y_i,y_j,\mathbf{X},E)$ captures label dependencies between connected nodes.
For notational simplicity, we omit $\mathbf{X}$ and $E$ in the potential functions, \textit{e.g.}, writing ${\theta}_i(y_i,\mathbf{X}, E)$ as ${\theta}_i(y_i)$.
Equivalently, Eq.~\eqref{pairwise_crf} admits an energy-based interpretation, where the negative sum of node and edge potentials defines the energy of a label configuration.
Such a treatment is attractive due to its maximum entropy property (\textit{i.e.}, minimal prior assumptions). That is, it assumes nothing about what is unknown, which is known as the “noninformative prior” principle~\citep{jeffreys1946invariant}.
Based on this formulation, a straightforward strategy is to generalize the pairwise CRF in Eq.~\eqref{pairwise_crf} to the multi-view setting\footnote{The graph structure can be constructed from geometric priors such as Euclidean distance or cosine similarity. Here, we adopt the $k$-nearest neighbor algorithm for its efficiency and wide use in multi-view graph modeling \citep{wang2025MEGNN, Lai_Li_Wang_Wang_2026}.}:
\begin{equation}\label{mv_crf}
	\begin{aligned}
		\!\! p_{\theta}(\mathbf{Y} \! \mid \! \mathcal{X},\mathcal{E})
		\! &= \!
		\frac{1}{\prod_{v=1}^{V} Z_{\theta}^{(v)}}
		\exp
		\Big\{
		\sum_{v=1}^{V}
		\Big[
		\sum_{i}
		\theta_i^{(v)}\left(y_i^{(v)}\right)  \\
		&\quad+
		\sum_{(i,j)\in E^{(v)}}
		\theta_{ij}^{(v)}
		\left(
		y_i^{(v)},y_j^{(v)}
		\right)
		\Big]
		\Big\}.
	\end{aligned}
\end{equation}
Here, $\mathbf{Y}=\{\mathbf{y}^{(v)}\}_{v=1}^{V}$ denotes the set of view-specific label configurations.
The final prediction can be obtained by fusing view-specific label distributions, \textit{e.g.}, via mean or max pooling.
Although Eq.~\eqref{mv_crf} enables structured prediction within each view, it ignores cross-view structural constraints.
As a result, complementary and consistent information across views cannot be fully exploited, and the model degenerates into independent inference over view-specific CRFs:
\begin{equation}\label{independent_view_crfs}
	p_{\theta}(\mathbf{Y}\mid \mathcal{X}, \mathcal{E})
	=
	\prod_{v=1}^{V}
	p_{\theta}^{(v)}
	\left(
	\mathbf{y}^{(v)}
	\mid
	\mathbf{X}^{(v)},E^{(v)}
	\right).
\end{equation}
To address this limitation, we introduce a consensus node $z_i$ for each sample $i$ and construct a sample-wise cross-view ego-net \citep{hamilton2017inductive}.
This structure connects the view-specific label variables $\{y_i^{(v)}\}_{v=1}^{V}$ through the consensus node, enabling cross-view information interaction and consistency regularization:
\begin{equation}\label{ego_net}
	{E}_i^{\mathrm{ego}}
	=
	\{(z_i,y_i^{(v)})\mid v=1,\ldots,V\}.
\end{equation}
In this way, different views are no longer treated as mutually independent CRF components.
Instead, they are coupled through view-consensus edge potentials, allowing a unified CRF to jointly model both intra-view and cross-view structural dependencies.
The resulting multi-view structured prediction objective is formulated as
\begin{equation}\label{coupled_mv_crf}
	\begin{aligned}
		\!\!\! p_{\theta}(\mathbf{Y},\! \mathbf{z} \! \mid \! \mathcal{X},\! \mathcal{E})
		\! &= \!
		\frac{1}{Z_{\theta}(\mathcal{X},\mathcal{E})}
		\exp
		\Big\{
		\sum_{v=1}^{V}
		\Big[
		\sum_{i}
		\theta_i^{(v)}\left(y_i^{(v)}\right)\\
		&+
		\sum_{(i,j)\in E^{(v)}}
		\theta_{ij}^{(v)}
		\left(y_i^{(v)},y_j^{(v)}\right)
		\Big]
		\\
		&+
		\sum_i
		\theta_i^z(z_i)
		\! + \!
		\sum_{v=1}^{V}\sum_i
		\theta_{iz}^{(v)}
		\left(y_i^{(v)},z_i\right)
		\Big\}.
	\end{aligned}
\end{equation}
Here, $\theta_i^{(v)}$ and $\theta_{ij}^{(v)}$ model node-label compatibility and intra-view label dependencies in the $v$-th view, respectively, while $\theta_i^z$ scores the consensus nodes and $\theta_{iz}^{(v)}$ captures cross-view consistency.
By optimizing this coupled multi-view objective, we can use the labels of the consensus nodes $\mathbf{z}$ as the final global structured predictions.
However, directly optimizing Eq.~\eqref{coupled_mv_crf} is computationally intractable due to the exponentially large label configuration space.
We therefore introduce an efficient learning strategy in the next subsection.

\subsection{Efficient Learning via Graph Proxy Networks}
In general, learning the multi-view structured prediction by maximizing the likelihood
$p_{\theta}(\mathbf{Y},\mathbf{z}\mid \mathcal{X},\mathcal{E})$ in Eq.~\eqref{coupled_mv_crf} is nontrivial, since the partition function $Z_{\theta}$ requires summing over an exponentially large label configuration space and is therefore intractable in practice.
One way to address this difficulty is to reformulate likelihood maximization as an equivalent maximin game \citep{wainwright2008graphical}\footnote{See \hyperref[app:maximin_derivation]{Appendix~A.1} for the derivation of the maximin game.}:
\begin{equation}\label{mv_maximin}
	\begin{aligned}
		&\!\!\!\!\!\max_\theta
		\log p_\theta(\mathbf{Y}^*,\mathbf z^*
		\!\mid\! \mathcal X,\mathcal E)
		\!\! \iff \!\!
		\max_\theta
		\min_q
		\mathcal L(\theta,q), \quad \!\!\!\!\!\!\mathrm{with}
		\\
		&\mathcal L(\theta,q)
		=
		\sum_{v=1}^{V}
		\sum_i
		\left[
		\theta_i^{(v)}(y_i^*)
		-
		\mathbb E_{q_i^{(v)}}
		\theta_i^{(v)}(y_i^{(v)})
		\right]
		\\
		&+
		\sum_{v=1}^{V}
		\sum_{(i,j)\in E^{(v)}} \! \!
		\left[
		\theta_{ij}^{(v)}(y_i^*,y_j^*)
		\! - \!
		\mathbb E_{q_{ij}^{(v)}}
		\theta_{ij}^{(v)}(y_i^{(v)} \! ,y_j^{(v)})
		\right]
		\\
		&+
		\sum_{v=1}^{V}
		\sum_i
		\left[
		\theta_{iz}^{(v)}(y_i^*,y_i^*)
		-
		\mathbb E_{q_{iz}^{(v)}}
		\theta_{iz}^{(v)}(y_i^{(v)},z_i)
		\right]
		\\
		&+
		\sum_i
		\left[
		\theta_i^z(y_i^*)
		-
		\mathbb E_{q_i^z}
		\theta_i^z(z_i)
		\right]
		- H[q(\mathbf{Y},\mathbf z)].
	\end{aligned}
\end{equation}
Here, $q(\mathbf{Y},\mathbf z)$ is a variational distribution over all view-specific and consensus label variables, whose entropy is defined as $H[q(\mathbf{Y},\mathbf z)] := -\sum_{\mathbf{Y},\mathbf z} q(\mathbf{Y},\mathbf z)\log q(\mathbf{Y},\mathbf z)$. Its local marginals $q_i^{(v)}$, $q_{ij}^{(v)}$, $q_i^z$, and $q_{iz}^{(v)}$ correspond to view-specific nodes, intra-view edges, consensus nodes, and ego-net edges, respectively.
At optimum, the $\theta$-functions are characterized by the moment-matching conditions\footnote{See \hyperref[app:moment_matching_derivation]{Appendix~A.2} for the moment-matching derivation.}:
\begin{equation}\label{mv_moment_matching}
	\begin{gathered}
		\!\!\! p_\theta(y_i^{(v)} \mid \mathcal X,\mathcal E)
		=
		\mathbb I_{y_i^*}\{y_i^{(v)}\},
		\!\! \quad \!\!
		p_\theta(z_i \mid \mathcal X,\mathcal E)
		=
		\mathbb I_{y_i^*}\{z_i\},
		\\
		p_\theta(y_i^{(v)},y_j^{(v)} \mid \mathcal X,\mathcal E)
		=
		\mathbb I_{(y_i^*,y_j^*)}
		\{(y_i^{(v)},y_j^{(v)})\},
		\\
		p_\theta(y_i^{(v)},z_i \mid \mathcal X,\mathcal E)
		=
		\mathbb I_{(y_i^*,y_i^*)}
		\{(y_i^{(v)},z_i)\}.
	\end{gathered}
\end{equation}
Here, $\mathbb I_a\{b\}$ denotes the indicator function, which equals $1$ if $b=a$ and $0$ otherwise.
Given the maximin game, $q$ and $\theta$ can be alternately optimized via coordinate descent \citep{sutton2012an}.
In each iteration, the inner optimization first updates the variational distribution $q$ so that its node and edge marginals approximate those induced by $p_\theta$. This inference step can be performed by MCMC, but its computational cost is usually high. Therefore, approximate inference methods such as loopy belief propagation (LBP) \citep{murphy1999loopy} are commonly adopted.\footnote{See \hyperref[app:lbp_inference]{Appendix~A.3} for the derivation of approximate inference with loopy belief propagation.}
Once $q$ is updated, the outer optimization updates the potential functions parameterized by $\theta$ via gradient descent, using the node and edge marginals estimated from $q$.

Although the maximin formulation in Eq.~\eqref{mv_maximin} provides a principled variational reformulation of the likelihood, it still requires updating $q$ at each optimization step to approximate the local marginals of $p_\theta$, which remains computationally expensive. Moreover, since the optimal $q$ of the inner minimization is generally intractable, learning can only rely on an approximate upper bound of the likelihood objective, making the optimization unstable. This issue is exacerbated when the potential functions are parameterized by highly nonlinear neural models.
Fortunately, previous studies \citep{wainwright2003tree,wainwright2008graphical} have revealed the intrinsic connection between node and edge marginals and the joint distribution in Markov networks, which motivates us to directly train simple proxy networks to approximate these marginals.
\begin{proposition}
	\label{prop:mv_spn}
	Let $\mathcal{Q}=\{q_i,q_{ij},q_i^z,q_{iz}\}$ be positive
	pseudomarginals\footnote{For notational simplicity, we omit the view superscript $(v)$.}
	satisfying the local consistency constraints\footnote{This local consistency can be guaranteed by iterative proportional fitting. See \hyperref[app:calibration]{Appendix~C.2} for details.}
	\[
	\begin{aligned}
		\sum_{y_j} q_{ij}(y_i,y_j)&=q_i(y_i),&
		\sum_{y_i} q_{ij}(y_i,y_j)&=q_j(y_j),\\
		\sum_{z_i} q_{iz}(y_i,z_i)&=q_i(y_i),&
		\sum_{y_i} q_{iz}(y_i,z_i)&=q_i^z(z_i).
	\end{aligned}
	\]
	If the potentials in Eq.~\eqref{coupled_mv_crf} are parameterized as
	\[
	\begin{aligned}
		\theta_i(y_i)&=\log q_i(y_i),&
		\theta_i^z(z_i)&=\log q_i^z(z_i),\\
		\theta_{ij}(y_i,y_j)
		\!\!&= \!\!
		\log
		\frac{q_{ij}(y_i,y_j)}
		{q_i(y_i)q_j(y_j)}, \!\!& \!\!
		\theta_{iz}(y_i,z_i)
		\!\! &= \!\!
		\log
		\frac{q_{iz}(y_i,z_i)}
		{q_i(y_i)q_i^z(z_i)},
	\end{aligned}
	\]
	then $\mathcal{Q}$ can be specified by a fixed point of the sum-product loopy belief propagation algorithm on the joint distribution $p_\theta$ in Eq.~\eqref{coupled_mv_crf}. Consequently, these pseudomarginals approximate the corresponding local marginals\footnote{This approximation is exact only on forests; on graphs with cycles, its error is controlled by the coupling strength of non-tree edges. See \hyperref[app:loopy_bounds]{Appendix~B.2} for details.}:
	\[
	\begin{gathered}
		q_i(y_i) \approx p_\theta(y_i\mid\mathcal X,\mathcal E),
		\quad
		q_{ij}(y_i, y_j)\approx p_\theta(y_i,y_j\mid\mathcal X,\mathcal E),
		\\
		q_i^z(z_i) \approx p_\theta(z_i\mid\mathcal X,\mathcal E),
		\quad
		q_{iz}(y_i, z_i) \approx p_\theta(y_i,z_i\mid\mathcal X,\mathcal E).
	\end{gathered}
	\]
\end{proposition}
The proof is provided in \hyperref[app:proof_fixed_point]{Appendix~B.1}.
Proposition~\ref{prop:mv_spn} implies that, when the potentials are constructed from the pseudomarginals $\mathcal{Q}$, these pseudomarginals approximate the corresponding local marginals of the joint distribution $p_\theta$.
Therefore, if $\mathcal{Q}$ is trained to match the empirical marginals, denoted by $\mathcal{Q}\approx \mathbb I$, then the moment-matching conditions in Eq.~\eqref{mv_moment_matching} are approximately satisfied.
Consequently, the resulting joint distribution $p_\theta(\mathbf{Y},\mathbf z\mid \mathcal X,\mathcal E)$ provides a principled approximation to the optimal likelihood solution.
Based on this observation, we bypass direct likelihood optimization and parameterize $\mathcal{Q}$ with simple neural encoders:
\begin{equation}\label{mv_heads}
	\begin{aligned}
		q_i^{(v)}(y_i)
		&=
		\operatorname{softmax}
		\left(
		\psi_i^{(v)}(\phi(\mathcal{X}, \mathcal{E}))
		\right)[y_i],
		\\
		q_i^z(z_i)
		&=
		\operatorname{softmax}
		\left(
		\psi_z(\phi(\mathcal{X}, \mathcal{E}))
		\right)[z_i],
		\\
		q_{ij}^{(v)}(y_i, y_j)
		&=
		\operatorname{softmax}
		\left(
		\psi_{ij}^{(v)}(\phi(\mathcal{X}, \mathcal{E}))
		\right)[y_i, y_j],
		\\
		q_{iz}^{(v)}(y_i, z_i)
		&=
		\operatorname{softmax}
		\left(
		\psi_{iz}^{(v)}(\phi(\mathcal{X}, \mathcal{E}))
		\right)[y_i, z_i].
	\end{aligned}
\end{equation}
Here, $\phi$ denotes the multi-view neural encoder, which can be instantiated by common GNN architectures, while $\psi$ denotes the prediction heads that map encoded representations to categorical pseudomarginals.
Specifically, for node-level pseudomarginals, $\psi$ maps a node representation to a $|\mathcal{Y}|$-dimensional logit vector, where $\mathcal{Y}$ is the node label set; for edge-level pseudomarginals, it maps a pair of representations to a $|\mathcal{Y}|\times|\mathcal{Y}|$-dimensional logit matrix. In practice, each $\psi$ can be implemented as a simple linear layer.
Given this parameterization, maximizing the intractable $p_\theta$ can be converted into learning pseudomarginals that match the empirical marginals, leading to the following proxy objective:
\begin{equation}\label{mv_proxy_objective}
	\begin{aligned}
		& \!\!\!\! \min_{\mathcal Q,\theta}
		\quad
		\sum_{v=1}^{V}
		\sum_i
		d(
		\mathbb I_{(y_i^*,y_i^*)}
		\{(y_i^{(v)},z_i)\},
		q_{iz}^{(v)}(y_i^{(v)},z_i)
		)\\
		& \!\!\!\!\!\! + \!\!
		\sum_{v=1}^{V}
		\sum_{(i,j)\in E^{(v)}}
		\!\!\!\!\! d(
		\mathbb I_{(y_i^*,y_j^*)}
		\{(y_i^{(v)},y_j^{(v)})\},
		q_{ij}^{(v)}(y_i^{(v)},y_j^{(v)})
		)\\
		&\!\!\!\!\!\! + \!\!
		\sum_{v=1}^{V}\!
		\sum_i\!
		d(
		\mathbb I_{y_i^*}\!\{y_i^{(v)}\}\!,\!
		q_i^{(v)}(y_i^{(v)})
		)
		\!+\!\!
		\sum_i\!
		d(
		\mathbb I_{y_i^*}\!\{z_i\}\!,\!
		q_i^z(z_i)
		).
	\end{aligned}
\end{equation}
Here, $d(\cdot,\cdot)$ can be any divergence measure between two distributions. By optimizing the above objective, the learned pseudomarginals are encouraged to match the empirical marginals, \textit{i.e.}, $\mathcal{Q}\approx \mathbb I$. Following Proposition~\ref{prop:mv_spn}, we then construct the potential functions from $\mathcal{Q}$, such that the local marginals of the resulting joint distribution satisfy $p_\theta \approx \mathcal{Q}\approx \mathbb I$.
The final consistency constraint can be omitted during optimization, since the optimal pseudomarginals $\mathcal{Q}$ should well approximate
the observed node and edge marginals, and hence will almost naturally satisfy the consistency constraint.\footnote{In practice, we add a local consistency regularizer to softly enforce this constraint. See \hyperref[app:training_objective]{Appendix~C.1} for details.}
\begin{table*}[t]
	\centering
	\small
	\setlength{\tabcolsep}{4.5pt}
	\begin{tabular}{l|cc|cc|cc|cc|cc}
		\toprule
		\multirow{2}{*}{Method}
		& \multicolumn{2}{c|}{ALOI}
		& \multicolumn{2}{c|}{COIL}
		& \multicolumn{2}{c|}{NUS-WIDE}
		& \multicolumn{2}{c|}{Scene15}
		& \multicolumn{2}{c}{YouTube} \\
		& Macro-F1 & Micro-F1
		& Macro-F1 & Micro-F1
		& Macro-F1 & Micro-F1
		& Macro-F1 & Micro-F1
		& Macro-F1 & Micro-F1 \\
		\midrule

		Co-GCN
		& 87.6\std{4.0} & 88.3\std{3.5}
		& 84.5\std{1.8} & 85.3\std{1.7}
		& 48.7\std{1.6} & 48.9\std{1.8}
		& 33.8\std{29.7} & 37.5\std{27.8}
		& 43.4\std{4.0} & 45.1\std{2.3} \\

		PDMF
		& 92.1\std{2.9} & 92.2\std{2.7}
		& 66.5\std{2.2} & 68.5\std{2.3}
		& 54.2\std{0.7} & 56.8\std{0.4}
		& 71.3\std{1.5} & 74.3\std{1.4}
		& 34.5\std{3.9} & 36.9\std{3.3} \\

		LGCN-FF
		& 96.2\std{0.4} & 96.2\std{0.4}
		& 89.7\std{0.4} & 89.4\std{0.3}
		& 36.8\std{1.9} & 41.1\std{0.9}
		& 66.0\std{0.7} & 70.1\std{0.5}
		& 55.5\std{1.4} & 57.1\std{1.1} \\

		ECMGD
		& 94.4\std{1.2} & 94.4\std{1.2}
		& 93.4\std{0.3} & 93.7\std{0.3}
		& OOM & OOM
		& 73.1\std{2.1} & 74.7\std{1.6}
		& 59.5\std{0.4} & 59.8\std{0.4} \\

		TUNED
		& 95.8\std{0.5} & 95.8\std{0.5}
		& 86.7\std{0.2} & 87.2\std{0.2}
		& 67.4\std{1.2} & 68.0\std{1.1}
		& \underline{74.6\std{0.9}} & \underline{76.7\std{0.7}}
		& 68.4\std{0.6} & 68.7\std{0.6} \\

		FUML
		& \underline{98.0\std{0.3}} & \underline{98.0\std{0.3}}
		& 87.4\std{2.2} & 87.7\std{2.0}
		& 69.3\std{0.8} & 69.5\std{0.8}
		& 70.5\std{2.4} & 72.4\std{1.8}
		& \underline{72.5\std{0.8}} & \underline{72.9\std{0.8}} \\

		KAMSSM
		& 94.3\std{0.6} & 94.3\std{0.6}
		& \underline{93.6\std{0.6}} & \underline{93.9\std{0.6}}
		& 65.5\std{0.1} & 65.3\std{0.1}
		& 67.8\std{0.2} & 69.1\std{0.2}
		& 57.6\std{1.0} & 58.0\std{1.1} \\

		CurvFlow
		& 70.7\std{1.8} & 73.8\std{1.8}
		& 89.1\std{0.5} & 89.6\std{0.5}
		& \underline{69.9\std{0.2}} & \underline{70.2\std{0.2}}
		& 72.9\std{0.8} & 74.6\std{0.7}
		& 54.4\std{1.3} & 55.7\std{1.1} \\

		\method
		& \textbf{98.8\std{0.3}} & \textbf{98.8\std{0.3}}
		& \textbf{94.9\std{1.9}} & \textbf{95.0\std{0.9}}
		& \textbf{70.8\std{0.3}} & \textbf{71.1\std{0.3}}
		& \textbf{78.3\std{0.1}} & \textbf{79.3\std{0.3}}
		& \textbf{77.8\std{0.3}} & \textbf{78.1\std{0.3}} \\

		\bottomrule
	\end{tabular}
	\caption{Classification results (mean\% $\pm$ std\%) on multi-view datasets. The best and second-best results are highlighted in bold and underlined, respectively. ``OOM'' indicates out-of-memory errors.}
	\label{tab:multi-view_results}
\end{table*}
This indicates that the learned joint distribution provides a near-optimal solution to the original likelihood maximization problem.
By training these graph proxy networks, we obtain an efficient and elegant learning procedure for multi-view structured prediction.\footnote{Since calibration fully satisfies local consistency, LBP is not needed; we read predictions directly from the consensus nodes.}
Next, we show that this formulation achieves substantial improvements over baselines across diverse multi-view scenarios.

\section{Experiments}
\subsection{Experimental Setup}
We evaluate \method across diverse application scenarios, including multi-view classification, heterogeneous graph node classification, and multi-omics cancer subtyping.\footnote{Additional experimental results, including convergence and hyperparameter sensitivity analyses, are provided in \hyperref[app:additional_results]{Appendix~E}.}
All results are averaged over five runs with different random seeds, and we report both the mean and standard deviation.

\paragraph{Datasets.}
We assess the generalization ability of \method on three representative multi-view learning scenarios. The multi-view classification task is evaluated on ALOI, COIL, NUS-WIDE, Scene15, and YouTube. The heterogeneous graph node classification task covers five standard benchmarks: ACM, AMiner, DBLP, FreeBase, and Yelp. The multi-omics cancer subtyping task involves five widely used cancer cohorts, including BRCA, CDRD, GBMLGG, TCGA, and UCEC. Detailed statistics of all datasets are reported in \hyperref[app:dataset_details]{Appendix~D.1}.

\paragraph{Baselines.}
We compare \method with representative baselines tailored to each evaluation scenario.
For multi-view classification, we consider Co-GCN \citep{li2020co}, PDMF \citep{xu2023progressive}, LGCN-FF \citep{chen2023learnable}, ECMGD \citep{lu2024towards}, TUNED \citep{huang2025trusted}, FUML \citep{duan2025deep}, KAMSSM \citep{liao2026static}, and CurvFlow \citep{huang2026multi}.
For heterogeneous graph node classification, we compare against HAN \citep{wang2019heterogeneous}, DMGI \citep{park2020unsupervised}, MRGCN \citep{huang2020mr}, SSDCM \citep{mitra2021semi}, MHGCN \citep{yu2022multiplex}, HMGE \citep{abdous2023hierarchical}, AMOGCN \citep{chen2024attributed}, and Hetero$^2$Net \citep{li2025heterophily}.
For multi-omics cancer subtyping, the baselines include SVM, Random Forest, DeepMO \citep{lin2020classifying}, MOGONET \citep{wang2021mogonet}, MoGCN \citep{li2022mogcn}, Moanna \citep{lupat2023moanna}, and MOSGAT \citep{wu2024mosgat}.
More details on these baselines are given in \hyperref[app:baseline_details]{Appendix~D.2}.

\begin{table*}[h]
	\centering
	\small
	\setlength{\tabcolsep}{4.5pt}
	\begin{tabular}{l|cc|cc|cc|cc|cc}
		\toprule
		\multirow{2}{*}{Method}
		& \multicolumn{2}{c|}{ACM}
		& \multicolumn{2}{c|}{AMiner}
		& \multicolumn{2}{c|}{DBLP}
		& \multicolumn{2}{c|}{FreeBase}
		& \multicolumn{2}{c}{Yelp} \\
		& Macro-F1 & Micro-F1
		& Macro-F1 & Micro-F1
		& Macro-F1 & Micro-F1
		& Macro-F1 & Micro-F1
		& Macro-F1 & Micro-F1 \\
		\midrule

		HAN
		& 91.5\std{0.7} & 91.4\std{0.2}
		& 72.3\std{0.6} & 84.8\std{0.1}
		& 89.3\std{0.4} & 90.4\std{0.4}
		& 48.8\std{3.4} & 62.1\std{2.4}
		& 48.3\std{0.3} & 48.9\std{0.6} \\

		DMGI
		& 86.7\std{0.6} & 86.8\std{0.3}
		& 30.3\std{0.7} & 65.5\std{0.5}
		& 65.7\std{0.2} & 71.1\std{1.0}
		& 41.1\std{1.9} & 54.8\std{2.1}
		& 51.6\std{0.4} & 69.8\std{0.2} \\

		MRGCN
		& 87.6\std{0.9} & 87.5\std{0.8}
		& 73.4\std{0.4} & 82.9\std{0.4}
		& 89.5\std{0.3} & 90.5\std{0.6}
		& 53.9\std{0.1} & 57.0\std{0.3}
		& 54.3\std{0.4} & 73.7\std{0.4} \\

		SSDCM
		& 87.6\std{0.2} & 87.6\std{0.3}
		& 26.2\std{0.5} & 55.5\std{0.8}
		& 89.4\std{0.5} & 89.9\std{0.9}
		& 53.9\std{2.9} & 53.9\std{2.9}
		& 52.7\std{0.8} & 70.2\std{0.5} \\

		MHGCN
		& 88.9\std{0.3} & 89.1\std{0.2}
		& 75.0\std{0.5} & \underline{85.2\std{0.4}}
		& \textbf{93.0\std{0.4}} & \textbf{93.6\std{0.5}}
		& \underline{54.4\std{1.3}} & 62.3\std{1.1}
		& 60.9\std{0.6} & 73.3\std{0.3} \\

		HMGE
		& 90.8\std{0.6} & 90.7\std{0.4}
		& 73.7\std{0.6} & 84.8\std{0.3}
		& 91.6\std{0.4} & 92.4\std{0.3}
		& 45.8\std{0.1} & 62.2\std{0.1}
		& 58.6\std{0.3} & 74.8\std{0.3} \\

		AMOGCN
		& \textbf{92.4\std{0.5}} & \textbf{92.4\std{0.6}}
		& \underline{75.7\std{0.4}} & 83.4\std{0.5}
		& 92.3\std{0.3} & 92.8\std{0.5}
		& 49.2\std{0.6} & \underline{63.6\std{0.1}}
		& 67.5\std{0.6} & 67.5\std{0.5} \\

		Hetero$^2$Net
		& 91.1\std{0.2} & 91.1\std{0.2}
		& 72.0\std{0.8} & 85.1\std{0.4}
		& 89.6\std{0.5} & 90.3\std{0.5}
		& OOM & OOM
		& \underline{68.5\std{6.1}} & \underline{76.8\std{1.1}} \\

		\method
		& \underline{91.9\std{0.2}} & \underline{91.8\std{0.2}}
		& \textbf{76.7\std{0.4}} & \textbf{86.2\std{0.1}}
		& \underline{92.9\std{0.5}} & \underline{93.4\std{0.4}}
		& \textbf{62.0\std{0.7}} & \textbf{67.3\std{0.5}}
		& \textbf{81.3\std{4.7}} & \textbf{82.9\std{3.1}} \\
		\bottomrule
	\end{tabular}
	\caption{Node classification results (mean\% $\pm$ std\%) on heterogeneous graph datasets. The best and second-best results are highlighted in bold and underlined, respectively. ``OOM'' indicates out-of-memory errors.}
	\label{tab:hetero_results}
\end{table*}

\begin{table*}[htbp]
	\centering
	\small
	\setlength{\tabcolsep}{4.5pt}
	\begin{tabular}{l|cc|cc|cc|cc|cc}
		\toprule
		\multirow{2}{*}{Method}
		& \multicolumn{2}{c|}{BRCA}
		& \multicolumn{2}{c|}{CDRD}
		& \multicolumn{2}{c|}{GBMLGG}
		& \multicolumn{2}{c|}{TCGA}
		& \multicolumn{2}{c}{UCEC} \\
		& Macro-F1 & Micro-F1
		& Macro-F1 & Micro-F1
		& Macro-F1 & Micro-F1
		& Macro-F1 & Micro-F1
		& Macro-F1 & Micro-F1 \\
		\midrule
		SVM
		& 43.6\std{0.0} & 70.2\std{0.0}
		& 43.3\std{0.0} & 76.3\std{0.0}
		& 39.4\std{0.0} & 52.0\std{0.0}
		& 61.4\std{0.0} & 68.0\std{0.0}
		& 28.0\std{0.0} & 72.5\std{0.0} \\

		RF
		& 68.8\std{0.0} & 80.2\std{0.0}
		& 48.9\std{0.0} & 77.6\std{0.0}
		& 47.0\std{0.0} & \underline{54.6\std{0.0}}
		& 52.0\std{0.0} & 67.0\std{0.0}
		& 28.7\std{0.0} & 72.5\std{0.0} \\

		DeepMO
		& \underline{76.4\std{4.9}} & \underline{81.4\std{2.1}}
		& 67.6\std{5.2} & 75.4\std{4.7}
		& \underline{51.1\std{2.2}} & 53.5\std{2.4}
		& 64.6\std{6.9} & 73.0\std{6.9}
		& \underline{53.8\std{1.9}} & 80.2\std{3.1} \\

		MOGONET
		& 58.9\std{2.6} & 71.6\std{1.5}
		& 59.9\std{0.7} & 75.1\std{2.2}
		& 43.6\std{2.7} & 49.2\std{1.5}
		& 38.5\std{0.4} & 42.1\std{0.7}
		& 43.7\std{0.6} & 75.4\std{1.9} \\

		MoGCN
		& 55.3\std{0.7} & 73.6\std{0.4}
		& \underline{67.7\std{4.6}} & \underline{77.9\std{1.2}}
		& 41.5\std{8.4} & 53.0\std{6.3}
		& \underline{66.7\std{0.4}} & \underline{73.9\std{0.4}}
		& 50.9\std{0.2} & 78.4\std{0.6} \\

		Moanna
		& 69.9\std{2.0} & 77.5\std{1.8}
		& 58.5\std{2.5} & 62.1\std{2.9}
		& 48.1\std{3.0} & 53.1\std{4.9}
		& 51.7\std{2.3} & 58.7\std{2.2}
		& 53.4\std{2.0} & 81.6\std{2.2} \\

		MOSGAT
		& 57.8\std{5.3} & 73.0\std{3.2}
		& 47.8\std{3.1} & 75.7\std{1.1}
		& 46.7\std{1.5} & 49.6\std{1.2}
		& OOM & OOM
		& 52.3\std{4.1} & \underline{82.1\std{1.9}} \\

		\method
		& \textbf{80.9\std{1.8}} & \textbf{84.8\std{1.4}}
		& \textbf{74.7\std{2.6}} & \textbf{81.1\std{2.6}}
		& \textbf{51.4\std{0.8}} & \textbf{56.8\std{0.9}}
		& \textbf{74.0\std{1.5}} & \textbf{80.4\std{0.2}}
		& \textbf{55.8\std{1.0}} & \textbf{83.7\std{1.8}} \\
		\bottomrule
	\end{tabular}
	\caption{Classification results (mean\% $\pm$ std\%) on multi-omics datasets. The best and second-best results are highlighted in bold and underlined, respectively. ``OOM'' indicates out-of-memory errors.}
	\label{tab:multi-omics_results}
\end{table*}

\paragraph{Settings and Hyperparameters.}
For all baseline methods, we follow the default hyperparameter settings recommended in their original papers. For the proposed \method, we adopt a unified architecture configuration across all experiments to avoid exhaustive task-specific tuning. Specifically, we use a two-layer MLP projector to map multi-view inputs into a shared $256$-dimensional latent space.
We then use standard encoder backbones to learn multi-view representations.
Finally, we employ single-layer prediction heads with $256$ hidden dimensions for node- and edge-level predictions. The dropout rate is fixed to $0.2$, the weight decay is set to $5 \times 10^{-4}$, and the maximum number of training epochs is set to $500$. We train \method using the Adam optimizer with a warmup-cosine learning rate schedule. The peak learning rate is selected from $\{10^{-2}, 10^{-3}\}$ according to validation performance, and the checkpoint with the best validation score is used for final testing.
More details of the network architecture are provided in \hyperref[app:encoder_architectures]{Appendix~D.3}.

\subsection{Performance}

\paragraph{Multi-view Classification.}
We use 10\% of the samples for training, 10\% for validation, and the remaining 80\% for testing. As shown in Table~\ref{tab:multi-view_results}, \method achieves the best Macro-F1 and Micro-F1 scores across all five datasets. In particular, it outperforms the strongest baselines on Scene15 by 3.7 and 2.6 percentage points, and on YouTube by 5.3 and 5.2 percentage points, respectively.
These consistent improvements demonstrate the effectiveness of jointly modeling structured output dependencies for multi-view prediction.

\paragraph{Heterogeneous Graph Node Classification.}
For node classification on heterogeneous graphs, we use 20\% of the labeled nodes for training, 20\% for validation, and the remaining 60\% for testing. As shown in Table~\ref{tab:hetero_results}, \method performs favorably across all five datasets, substantially outperforming baselines on AMiner, FreeBase, and Yelp while remaining competitive with state-of-the-art methods on ACM and DBLP. These results demonstrate that structured output modeling enables \method to learn more reliable node representations and predictions on heterogeneous graphs.

\paragraph{Multi-omics Cancer Subtyping.}
Table~\ref{tab:multi-omics_results} reports the cancer subtyping results, using 10\% of the samples for training, 10\% for validation, and the remaining 80\% for testing. \method consistently outperforms all baselines across the five datasets, demonstrating its robustness across diverse cancer types and multi-omics profiles.
These results indicate that, by explicitly modeling structural dependencies among labels, \method captures the complex biological relationships encoded across complementary omics modalities, yielding more reliable subtype representations and predictions.

\begin{figure}[t]
	\centering
	\includegraphics[width=1\linewidth]{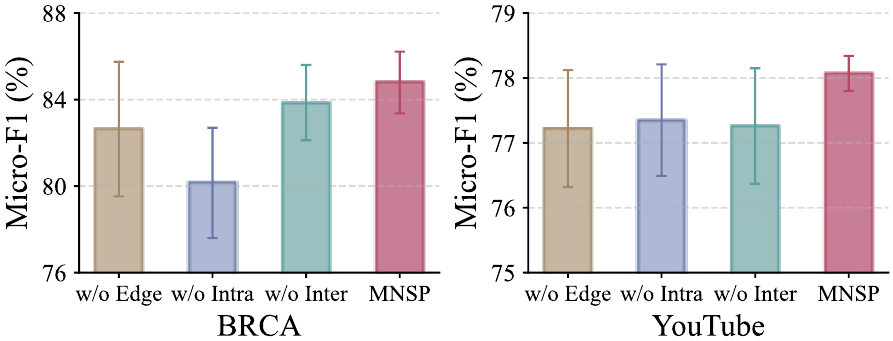}
	\caption{Ablation study of \method.
	}
	\label{fig:ablation}
\end{figure}

\subsection{Ablation Study}
We conduct ablation studies to answer two questions: i) whether explicitly modeling the prediction structure is essential for performance improvement, and ii) how intra-view and inter-view structural dependencies contribute to the final performance. For the first question, we remove all edge-potential components from \method, namely the prediction modules for $q_{ij}(y_i, y_j)$ and $q_{iz}(y_i, z_i)$, leading to the w/o Edge variant. For the second question, we separately remove the intra-view structural module for $q_{ij}(y_i, y_j)$ and the inter-view structural module for $q_{iz}(y_i, z_i)$, obtaining w/o Intra and w/o Inter, respectively. We compare these three variants with the full \method.
As shown in Figure~\ref{fig:ablation}, all three variants consistently underperform the full \method, confirming the effectiveness of prediction-structure modeling.
In addition, the results suggest that both intra-view label dependencies among samples and inter-view structural dependencies contribute to the final performance, while the former generally plays a more critical role in most cases.

\begin{figure}[t]
	\centering
	\includegraphics[width=1\linewidth]{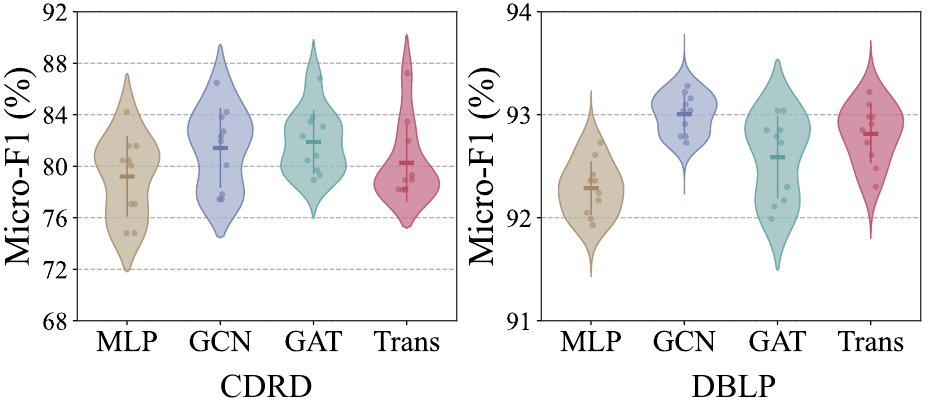}
	\caption{Performance comparison with different backbones.}
	\label{fig:cross_arche}
\end{figure}

\subsection{Cross-architecture Generalization}
Before predicting the pseudomarginals $\mathcal{Q}$ with the prediction heads, \method first performs intra- and inter-view information fusion and representation updating through an encoder backbone. To examine whether the effectiveness of \method is tied to a specific architecture, we instantiate four standard encoder backbones, including MLP, GCN, GAT, and Transformer, and report their performance in Figure~\ref{fig:cross_arche}. As expected, the choice of encoder directly affects the final performance of \method. Nevertheless, all four backbones achieve competitive results within our framework, demonstrating that \method generalizes well across different architectures.

\begin{figure}[!t]
	\centering
	\includegraphics[width=1\linewidth]{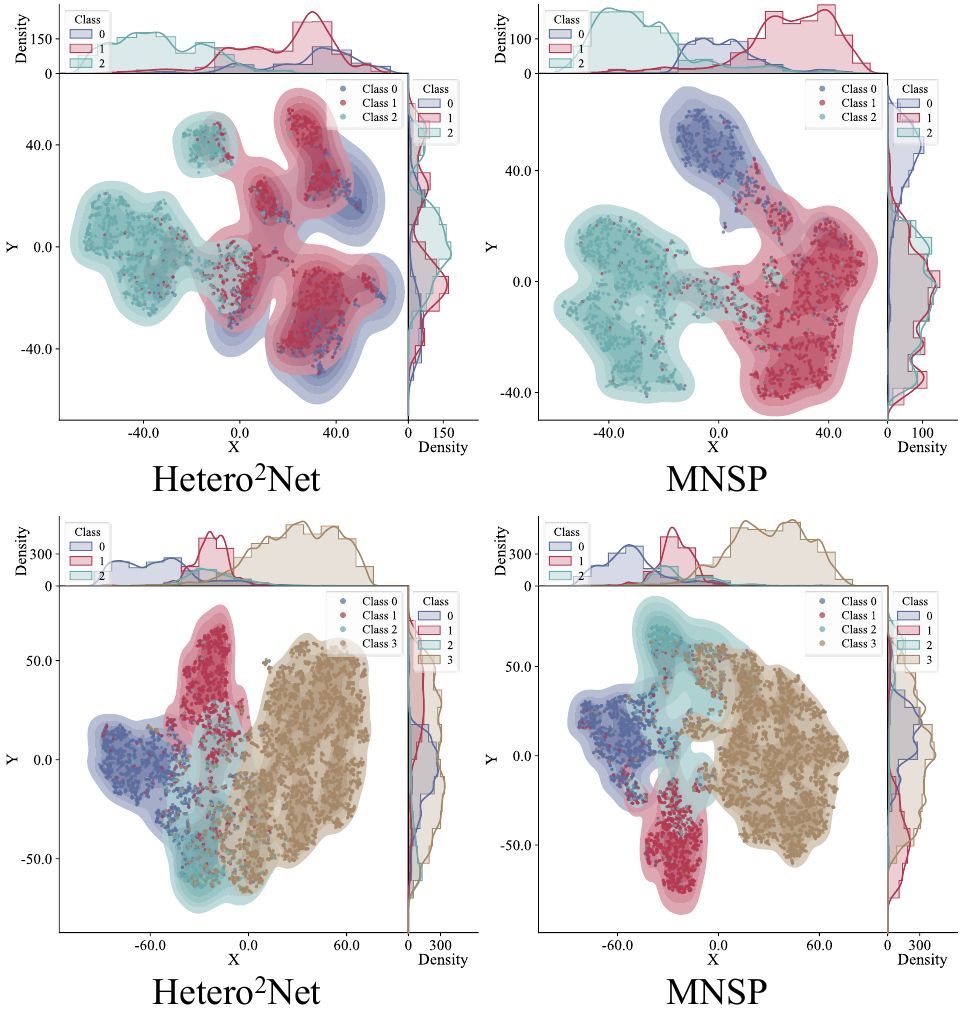}
	\caption{t-SNE visualizations of embeddings learned by Hetero$^2$Net and \method on the heterogeneous graph datasets Yelp (top row) and AMiner (bottom row).}
	\label{fig:tsne}
\end{figure}

\subsection{Visualization}
To qualitatively assess the learned representations, we use t-SNE to visualize the predictive representations of \method and Hetero$^2$Net on Yelp and AMiner. As shown in Figure~\ref{fig:tsne}, Hetero$^2$Net exhibits substantial class overlap and fragmented cluster structures on both datasets. In contrast, \method organizes samples from the same class into more compact and coherent regions while producing clearer boundaries between different classes. This improvement is especially evident on Yelp, where the three classes become more distinctly separated and the extensive central overlap is markedly reduced.
These results suggest that jointly modeling intra- and inter-view output dependencies helps \method preserve class-level structure and learn more discriminative representations.

\subsection{Efficiency Comparison}
Having established the competitive predictive performance of \method, we further investigate its computational efficiency. We use a standard GCN as the baseline and compare direct maximin-game optimization with the proxy-based learning strategy of \method. For a fair comparison, all three methods adopt the same GCN backbone and are trained for a fixed number of 500 epochs. We report the average runtime per epoch in Table~\ref{tab:efficiency_comparison}. Direct maximin optimization requires repeated iterative inference and thus incurs substantial computational overhead. In contrast, \method reduces the per-epoch runtime by approximately $23\times$--$205\times$ while consistently achieving higher ACC. These results demonstrate the acceleration provided by proxy-based structured learning.

\begin{table}[t]
	\centering
	\footnotesize
	\setlength{\tabcolsep}{2.75pt}
	\begin{tabular}{l|cc|cc|cc|cc}
		\toprule
		\multirow{2}{*}{Method}
		& \multicolumn{2}{c|}{BRCA}
		& \multicolumn{2}{c|}{CDRD}
		& \multicolumn{2}{c|}{ALOI}
		& \multicolumn{2}{c}{COIL} \\
		& ACC & Time
		& ACC & Time
		& ACC & Time
		& ACC & Time \\
		\midrule
		GCN
		& 83.3 & 15
		& 68.4 & 15
		& 95.1 & 20
		& 93.8 & 21 \\

		Maximin
		& 80.4 & 3057
		& 73.2 & 13540
		& 96.3 & 3760
		& 87.1 & 10137 \\

		\method
		& 84.4 & 95
		& 78.2 & 66
		& 98.3 & 162
		& 95.0 & 151 \\
		\bottomrule
	\end{tabular}
	\caption{Comparison of ACC (\%) and per-epoch runtime (ms) for different methods using the same GCN backbone.}
	\label{tab:efficiency_comparison}
\end{table}

\section{Discussion and Conclusion}
In this work, we formulate multi-view learning as a structured prediction problem. Building on pairwise conditional random fields, we derive a unified objective that jointly models intra- and inter-view output dependencies. Because direct maximum-likelihood training leads to a costly maximin problem, we further introduce a tractable proxy that enables lightweight graph-based networks to efficiently yield near-optimal solutions. Extensive experiments on diverse real-world tasks demonstrate the effectiveness of our approach.

\paragraph{Limitations \& Future Work.}
A primary limitation of our method is the computational cost of CRF-based learning and inference, particularly for large or densely connected graphs and tasks with large label spaces. The pairwise-potential term in Eq.~\eqref{pairwise_crf} requires predicting a $|\mathcal{Y}|\times|\mathcal{Y}|$ logit matrix for every edge, causing the computational and memory costs to grow with the number of edges and quadratically with the label-space cardinality. Scaling structured prediction to such settings remains important future work. Another promising direction is generalization to unseen view configurations and out-of-distribution settings. By capturing regularities among valid label configurations, structured prediction may provide a useful inductive bias under view or distribution shifts.

\section*{Acknowledgments}
This work is in part supported by the National Natural Science Foundation of China under Grants U25A20527 and 62276065, and the Fujian Provincial Natural Science Foundation of China under Grants 2024J01510026 and 2025J01585.

\bibliography{references}

% ---------------------------------------------------------------
% Appendix
% ---------------------------------------------------------------
\onecolumn
\MNSPAppendixLayout

\begin{center}
	\LARGE
	\textbf{Appendix for ``Learning Multi-View Structured Prediction via Graph Proxy Networks''}
\end{center}

\setcounter{tocdepth}{2}

\begingroup
{\small\tableofcontents}
\endgroup

\appendix

\section{Derivations}
\subsection{Derivation of the Maximin Game}
\label{app:maximin_derivation}
For clarity, we condition on $(\mathcal X,\mathcal E)$ throughout and
omit them when no ambiguity arises. Define the score of a joint label
configuration $(\mathbf Y,\mathbf z)$ as
\begin{equation*}
	\begin{aligned}
		S_\theta(\mathbf Y,\mathbf z)
		={}&
		\sum_{v=1}^{V}\sum_i
		\theta_i^{(v)}(y_i^{(v)})
		+
		\sum_{v=1}^{V}
		\sum_{(i,j)\in E^{(v)}}
		\theta_{ij}^{(v)}
		(y_i^{(v)},y_j^{(v)})
		\\
		&+
		\sum_i\theta_i^z(z_i)
		+
		\sum_{v=1}^{V}\sum_i
		\theta_{iz}^{(v)}(y_i^{(v)},z_i).
	\end{aligned}
\end{equation*}
Accordingly, the coupled multi-view CRF can be written compactly as
\begin{equation*}
	p_\theta(\mathbf Y,\mathbf z\mid\mathcal X,\mathcal E)
	=
	\frac{\exp\{S_\theta(\mathbf Y,\mathbf z)\}}
	{Z_\theta(\mathcal X,\mathcal E)},
	\quad \mathrm{where} \quad
	Z_\theta(\mathcal X,\mathcal E)
	=
	\sum_{\mathbf Y,\mathbf z}
	\exp\{S_\theta(\mathbf Y,\mathbf z)\}.
\end{equation*}
Therefore, the conditional log-likelihood of the observed configuration
$(\mathbf Y^*,\mathbf z^*)$ is
\begin{equation*}
	\log p_\theta(\mathbf Y^*,\mathbf z^*
	\mid\mathcal X,\mathcal E)
	=
	S_\theta(\mathbf Y^*,\mathbf z^*)
	-
	\log Z_\theta(\mathcal X,\mathcal E).
\end{equation*}
Let $\Delta$ denote the probability simplex over all joint
configurations $(\mathbf Y,\mathbf z)$:
\begin{equation*}
	\Delta
	=
	\Big\{
	q(\mathbf Y,\mathbf z)\geq 0:
	\sum_{\mathbf Y,\mathbf z}
	q(\mathbf Y,\mathbf z)=1
	\Big\}.
\end{equation*}
For any $q\in\Delta$, its KL divergence from the CRF distribution is
\begin{equation}
	\label{app:kl_expansion}
	\begin{aligned}
		\mathrm{KL}(q\|p_\theta)
		&=
		\sum_{\mathbf Y,\mathbf z}
		q(\mathbf Y,\mathbf z)
		\log
		\frac{q(\mathbf Y,\mathbf z)}
		{p_\theta(\mathbf Y,\mathbf z\mid\mathcal X,\mathcal E)}
		\\
		&=
		-H[q(\mathbf Y,\mathbf z)]
		-\mathbb E_q[S_\theta(\mathbf Y,\mathbf z)]
		+\log Z_\theta(\mathcal X,\mathcal E),
	\end{aligned}
\end{equation}
where
\begin{equation*}
	H[q(\mathbf Y,\mathbf z)]
	=
	-\sum_{\mathbf Y,\mathbf z}
	q(\mathbf Y,\mathbf z)
	\log q(\mathbf Y,\mathbf z)
\end{equation*}
is the entropy of the joint variational distribution.
Rearranging Eq.~\eqref{app:kl_expansion} gives
\begin{equation*}
	\mathbb E_q[S_\theta]
	+
	H[q]
	=
	\log Z_\theta
	-
	\mathrm{KL}(q\|p_\theta)
	\leq
	\log Z_\theta.
\end{equation*}
Equality is attained when
$q^*(\mathbf Y,\mathbf z)
=
p_\theta(\mathbf Y,\mathbf z\mid\mathcal X,\mathcal E).$
Hence, by the Gibbs variational principle,
\begin{equation}
	\label{app:gibbs_variational}
	\log Z_\theta(\mathcal X,\mathcal E)
	=
	\max_{q\in\Delta}
	\left\{
	\mathbb E_q[S_\theta(\mathbf Y,\mathbf z)]
	+
	H[q(\mathbf Y,\mathbf z)]
	\right\}.
\end{equation}
Substituting Eq.~\eqref{app:gibbs_variational} into the log-likelihood
expression above yields
\begin{equation*}
	\begin{aligned}
		\log p_\theta(\mathbf Y^*,\mathbf z^*
		\mid\mathcal X,\mathcal E)
		=
		\min_{q\in\Delta}
		\Big\{
		S_\theta(\mathbf Y^*,\mathbf z^*)
		-
		\mathbb E_q[S_\theta(\mathbf Y,\mathbf z)]
		-
		H[q(\mathbf Y,\mathbf z)]
		\Big\}.
	\end{aligned}
\end{equation*}
To expand the expected score, let the local marginals induced by the
joint distribution $q$ be
\begin{equation*}
	\begin{alignedat}{2}
		q_i^{(v)}(a)
		&= \sum_{\mathbf Y,\mathbf z}
		q(\mathbf Y,\mathbf z)
		\mathbb I\{y_i^{(v)}=a\},
		\qquad&
		q_{ij}^{(v)}(a,b)
		&= \sum_{\mathbf Y,\mathbf z}
		q(\mathbf Y,\mathbf z)
		\mathbb I\{y_i^{(v)}=a,y_j^{(v)}=b\},
		\\
		q_i^z(c)
		&= \sum_{\mathbf Y,\mathbf z}
		q(\mathbf Y,\mathbf z)
		\mathbb I\{z_i=c\},
		\qquad&
		q_{iz}^{(v)}(a,c)
		&= \sum_{\mathbf Y,\mathbf z}
		q(\mathbf Y,\mathbf z)
		\mathbb I\{y_i^{(v)}=a,z_i=c\}.
	\end{alignedat}
\end{equation*}
Using the additive decomposition of $S_\theta$ above, we obtain
\begin{equation*}
	\begin{aligned}
		\mathbb E_q[S_\theta]
		={}&
		\sum_{v=1}^{V}\sum_i
		\mathbb E_{q_i^{(v)}}
		\left[
		\theta_i^{(v)}(y_i^{(v)})
		\right]
		+
		\sum_{v=1}^{V}
		\sum_{(i,j)\in E^{(v)}}
		\mathbb E_{q_{ij}^{(v)}}
		\left[
		\theta_{ij}^{(v)}
		(y_i^{(v)},y_j^{(v)})
		\right]
		\\
		&+
		\sum_i
		\mathbb E_{q_i^z}
		\left[
		\theta_z(z_i)
		\right]
		+
		\sum_{v=1}^{V}\sum_i
		\mathbb E_{q_{iz}^{(v)}}
		\left[
		\theta_{iz}^{(v)}(y_i^{(v)},z_i)
		\right].
	\end{aligned}
\end{equation*}
Since all views describe the same sample, their observed labels and the
corresponding consensus label are tied during training:
\begin{equation*}
	y_i^{(v)*}=z_i^*=y_i^*,
	\qquad
	v=1,\ldots,V.
\end{equation*}
Substituting the expected score above into the variational
representation of the likelihood gives
\begin{equation}
	\label{app:expanded_maximin}
	\begin{aligned}
		\mathcal L(\theta,q)
		={}&
		\sum_{v=1}^{V}\sum_i
		\left[
		\theta_i^{(v)}(y_i^*)
		-
		\mathbb E_{q_i^{(v)}}
		\left[
		\theta_i^{(v)}(y_i^{(v)})
		\right]
		\right]
		\\
		&+
		\sum_{v=1}^{V}
		\sum_{(i,j)\in E^{(v)}}
		\left[
		\theta_{ij}^{(v)}(y_i^*,y_j^*)
		-
		\mathbb E_{q_{ij}^{(v)}}
		\left[
		\theta_{ij}^{(v)}
		(y_i^{(v)},y_j^{(v)})
		\right]
		\right]
		\\
		&+
		\sum_{v=1}^{V}\sum_i
		\left[
		\theta_{iz}^{(v)}(y_i^*,y_i^*)
		-
		\mathbb E_{q_{iz}^{(v)}}
		\left[
		\theta_{iz}^{(v)}(y_i^{(v)},z_i)
		\right]
		\right]
		\\
		&+
		\sum_i
		\left[
		\theta_z(y_i^*)
		-
		\mathbb E_{q_i^z}
		\left[
		\theta_z(z_i)
		\right]
		\right]
		-
		H[q(\mathbf Y,\mathbf z)].
	\end{aligned}
\end{equation}
Finally, maximizing both sides over $\theta$ yields the equivalent
maximin formulation
\begin{equation}
	\label{app:final_maximin}
	\max_\theta
	\log p_\theta(\mathbf Y^*,\mathbf z^*
	\mid\mathcal X,\mathcal E)
	=
	\max_\theta
	\min_{q\in\Delta}
	\mathcal L(\theta,q).
\end{equation}
The equivalence above is exact when $q$ ranges over the full joint
probability simplex $\Delta$. In particular, the solution of the inner
problem is
$q^*(\mathbf Y,\mathbf z)
=
p_\theta(\mathbf Y,\mathbf z\mid\mathcal X,\mathcal E).$

\subsection{Derivation of the Moment-Matching Conditions}
\label{app:moment_matching_derivation}
We derive the moment-matching conditions from the maximin formulation
introduced in the main text. Throughout this subsection, the potential
table entries are treated as free coordinates, and the conditioning
variables $(\mathcal X,\mathcal E)$ are omitted when no ambiguity
arises.

For any candidate labels $a,b,c\in\mathcal Y$, the expectations in
$\mathcal L(\theta,q)$ can be written as
\begin{equation*}
	\begin{alignedat}{2}
		\mathbb E_{q_i^{(v)}}
		[\theta_i^{(v)}(y_i^{(v)})]
		&=
		\sum_a q_i^{(v)}(a)\theta_i^{(v)}(a),
		\qquad&
		\mathbb E_{q_{ij}^{(v)}}
		[\theta_{ij}^{(v)}(y_i^{(v)},y_j^{(v)})]
		&=
		\sum_{a,b}
		q_{ij}^{(v)}(a,b)\theta_{ij}^{(v)}(a,b),
		\\
		\mathbb E_{q_i^z}
		[\theta_i^z(z_i)]
		&=
		\sum_c q_i^z(c)\theta_i^z(c),
		\qquad&
		\mathbb E_{q_{iz}^{(v)}}
		[\theta_{iz}^{(v)}(y_i^{(v)},z_i)]
		&=
		\sum_{a,c}
		q_{iz}^{(v)}(a,c)\theta_{iz}^{(v)}(a,c).
	\end{alignedat}
\end{equation*}
The entropy term $H[q(\mathbf Y,\mathbf z)]$ does not depend explicitly
on $\theta$. Therefore, differentiating $\mathcal L(\theta,q)$ with
respect to each potential entry gives
\begin{equation}
	\label{app:mm_gradients}
	\begin{alignedat}{2}
		\frac{\partial\mathcal L}
		{\partial\theta_i^{(v)}(a)}
		&=
		\mathbb I\{a=y_i^*\}
		-
		q_i^{(v)}(a),
		\qquad&
		\frac{\partial\mathcal L}
		{\partial\theta_{ij}^{(v)}(a,b)}
		&=
		\mathbb I\{a=y_i^*,\,b=y_j^*\}
		-
		q_{ij}^{(v)}(a,b),
		\\
		\frac{\partial\mathcal L}
		{\partial\theta_i^z(c)}
		&=
		\mathbb I\{c=y_i^*\}
		-
		q_i^z(c),
		\qquad&
		\frac{\partial\mathcal L}
		{\partial\theta_{iz}^{(v)}(a,c)}
		&=
		\mathbb I\{a=y_i^*,\,c=y_i^*\}
		-
		q_{iz}^{(v)}(a,c).
	\end{alignedat}
\end{equation}
At a finite saddle point $(\theta^*,q^*)$, stationarity with respect to
the free potential entries requires the gradients in
Eq.~\eqref{app:mm_gradients} to vanish. Consequently,
\begin{equation*}
	\begin{alignedat}{2}
		q_i^{(v)*}(a)
		&=
		\mathbb I\{a=y_i^*\},
		\qquad&
		q_{ij}^{(v)*}(a,b)
		&=
		\mathbb I\{a=y_i^*,\,b=y_j^*\},
		\\
		q_i^{z*}(c)
		&=
		\mathbb I\{c=y_i^*\},
		\qquad&
		q_{iz}^{(v)*}(a,c)
		&=
		\mathbb I\{a=y_i^*,\,c=y_i^*\}.
	\end{alignedat}
\end{equation*}
These equalities state that the local marginals of the variational
distribution must match the corresponding empirical marginals.

As shown in Appendix~\ref{app:maximin_derivation}, when $q$ ranges over
the full joint probability simplex, the exact solution of the inner
problem is
\begin{equation*}
	q^*(\mathbf Y,\mathbf z)
	=
	p_{\theta^*}(\mathbf Y,\mathbf z
	\mid\mathcal X,\mathcal E).
\end{equation*}
Its local marginals therefore coincide with the corresponding
marginals induced by the coupled multi-view CRF:
\begin{equation*}
	\begin{alignedat}{2}
		q_i^{(v)*}(a)
		&=
		p_{\theta^*}(y_i^{(v)}=a
		\mid\mathcal X,\mathcal E),
		\qquad&
		q_{ij}^{(v)*}(a,b)
		&=
		p_{\theta^*}(y_i^{(v)}=a,y_j^{(v)}=b
		\mid\mathcal X,\mathcal E),
		\\
		q_i^{z*}(c)
		&=
		p_{\theta^*}(z_i=c
		\mid\mathcal X,\mathcal E),
		\qquad&
		q_{iz}^{(v)*}(a,c)
		&=
		p_{\theta^*}(y_i^{(v)}=a,z_i=c
		\mid\mathcal X,\mathcal E).
	\end{alignedat}
\end{equation*}
Combining the two sets of equalities yields the desired
moment-matching conditions:
\begin{equation}
	\label{app:mv_moment_matching}
	\begin{alignedat}{2}
		p_{\theta^*}(y_i^{(v)}
		\mid\mathcal X,\mathcal E)
		&=
		\mathbb I_{y_i^*}\{y_i^{(v)}\},
		\qquad&
		p_{\theta^*}(y_i^{(v)},y_j^{(v)}
		\mid\mathcal X,\mathcal E)
		&=
		\mathbb I_{(y_i^*,y_j^*)}
		\{(y_i^{(v)},y_j^{(v)})\},
		\\
		p_{\theta^*}(z_i
		\mid\mathcal X,\mathcal E)
		&=
		\mathbb I_{y_i^*}\{z_i\},
		\qquad&
		p_{\theta^*}(y_i^{(v)},z_i
		\mid\mathcal X,\mathcal E)
		&=
		\mathbb I_{(y_i^*,y_i^*)}
		\{(y_i^{(v)},z_i)\}.
	\end{alignedat}
\end{equation}
Here, the equality $z_i^*=y_i^*$ follows from the shared-label
supervision used for the consensus variable. Eq.~
\eqref{app:mv_moment_matching} thus requires the model-implied node,
intra-view edge, consensus-node, and ego-net edge marginals to match
their empirical counterparts.
These pointwise conditions characterize the ideal unregularized
maximum-likelihood solution when the potential entries are optimized
independently.

\subsection{Loopy Belief Propagation as Approximate Inference}
\label{app:lbp_inference}

The inner problem of the maximin game requires the local marginals of
the coupled CRF distribution. Exact computation of these marginals is
generally intractable because it requires summation over all joint label
configurations. We therefore describe how loopy belief propagation
(LBP) provides a tractable approximation.

\paragraph{Sum-product message passing.}
Let $\mathcal N_i^{(v)}
=
\{j:(i,j)\in E^{(v)}\}$
denote the intra-view neighbors of node $i$ in view $v$. We use
$m_{j\to i}^{(v)}$ for an intra-view message,
$m_{i\to z}^{(v)}$ for a message from $y_i^{(v)}$ to $z_i$, and
$m_{z\to i}^{(v)}$ for the reverse message. For labels
$a,b,c\in\mathcal Y$, the sum-product updates are
\begin{equation}
	\label{app:mv_lbp_updates}
	\begin{aligned}
		\widetilde m_{i\to j}^{(v)}(b)
		&=
		\sum_a
		\exp\!\left\{
		\theta_i^{(v)}(a)
		+
		\theta_{ij}^{(v)}(a,b)
		\right\}
		m_{z\to i}^{(v)}(a)
		\prod_{k\in\mathcal N_i^{(v)}\setminus j}
		m_{k\to i}^{(v)}(a),
		\\
		\widetilde m_{i\to z}^{(v)}(c)
		&=
		\sum_a
		\exp\!\left\{
		\theta_i^{(v)}(a)
		+
		\theta_{iz}^{(v)}(a,c)
		\right\}
		\prod_{k\in\mathcal N_i^{(v)}}
		m_{k\to i}^{(v)}(a),
		\\
		\widetilde m_{z\to i}^{(v)}(a)
		&=
		\sum_c
		\exp\!\left\{
		\theta_i^z(c)
		+
		\theta_{iz}^{(v)}(a,c)
		\right\}
		\prod_{\substack{u=1\\u\neq v}}^{V}
		m_{i\to z}^{(u)}(c).
	\end{aligned}
\end{equation}
Each message is normalized over the state of its receiving variable.
The updates are iterated until the maximum change between consecutive
messages or beliefs falls below a prescribed tolerance. Damping may be
used to improve numerical stability, although it does not guarantee
convergence on arbitrary loopy graphs.

Once the messages converge, the singleton beliefs are computed as
\begin{equation}
	\label{app:mv_lbp_beliefs}
	\begin{aligned}
		b_i^{(v)}(a)
		&\propto
		\exp\{\theta_i^{(v)}(a)\}
		m_{z\to i}^{(v)}(a)
		\prod_{k\in\mathcal N_i^{(v)}}
		m_{k\to i}^{(v)}(a),
		\qquad
		b_i^z(c)
		\propto
		\exp\{\theta_i^z(c)\}
		\prod_{v=1}^{V}
		m_{i\to z}^{(v)}(c).
	\end{aligned}
\end{equation}
To obtain pairwise beliefs, define the cavity quantities
\[
\begin{gathered}
	\begin{aligned}
		\eta_{i\setminus j}^{(v)}(a)
		&=
		\exp\{\theta_i^{(v)}(a)\}
		m_{z\to i}^{(v)}(a)
		\prod_{k\in\mathcal N_i^{(v)}\setminus j}
		m_{k\to i}^{(v)}(a),
	\end{aligned}
	\\
	\begin{alignedat}{2}
		\eta_{i\setminus z}^{(v)}(a)
		&=
		\exp\{\theta_i^{(v)}(a)\}
		\prod_{k\in\mathcal N_i^{(v)}}
		m_{k\to i}^{(v)}(a),
		\qquad&
		\eta_{z_i\setminus v}(c)
		&=
		\exp\{\theta_i^z(c)\}
		\prod_{\substack{u=1\\u\neq v}}^{V}
		m_{i\to z}^{(u)}(c).
	\end{alignedat}
\end{gathered}
\]
The corresponding intra-view and ego-net edge beliefs are
\[
\begin{aligned}
	b_{ij}^{(v)}(a,b)
	&\propto
	\exp\{\theta_{ij}^{(v)}(a,b)\}
	\eta_{i\setminus j}^{(v)}(a)
	\eta_{j\setminus i}^{(v)}(b),
	\qquad
	b_{iz}^{(v)}(a,c)
	\propto
	\exp\{\theta_{iz}^{(v)}(a,c)\}
	\eta_{i\setminus z}^{(v)}(a)
	\eta_{z_i\setminus v}(c).
\end{aligned}
\]
All beliefs are normalized to sum to one.

\paragraph{Exactness on trees.}
The following result explains the probabilistic meaning of
belief propagation.

\begin{proposition}
	\label{prop:bp_exact_bethe}
	Assume that all potentials are strictly positive.
	If the coupled graphical model is acyclic, sum-product belief
	propagation converges after a finite number of message-passing rounds,
	and the resulting beliefs equal the exact local marginals:
	\[
	\begin{aligned}
		b_i^{(v)} &= p_\theta(y_i^{(v)}\mid\mathcal X,\mathcal E),
		&\qquad
		b_i^z &= p_\theta(z_i\mid\mathcal X,\mathcal E),
		\\
		b_{ij}^{(v)}
		&=
		p_\theta(y_i^{(v)},y_j^{(v)}
		\mid\mathcal X,\mathcal E),
		&
		b_{iz}^{(v)}
		&=
		p_\theta(y_i^{(v)},z_i
		\mid\mathcal X,\mathcal E).
	\end{aligned}
	\]
	For a graph with cycles, every positive LBP fixed point defines locally
	consistent beliefs that constitute a stationary point of the Bethe
	free energy.
\end{proposition}

\begin{proof}
	Consider first an acyclic graph and remove an arbitrary edge
	$(u,r)$. The removal separates the graph into two subtrees. By induction
	from the leaves, the message $m_{u\to r}(x_r)$ equals, up to a positive
	normalization constant, the partial partition function obtained by
	summing over all variables in the subtree rooted at $u$ while holding
	$x_r$ fixed:
	\[
	m_{u\to r}(x_r)
	\propto
	\sum_{\mathbf x_{\mathcal T_{u\to r}}}
	\prod_{s\in\mathcal T_{u\to r}}\psi_s(x_s)
	\prod_{(s,t)\in\mathcal T_{u\to r}}
	\psi_{st}(x_s,x_t)
	\psi_{ur}(x_u,x_r).
	\]
	The claim is immediate for a leaf. Assuming it holds for all incoming
	subtrees of $u$, multiplying their messages and summing over $x_u$
	gives the same expression for the enlarged subtree. Multiplying all
	incoming messages at a node therefore reconstructs the complete
	unnormalized marginal at that node. The same argument applied to the
	two components adjacent to an edge gives its exact pairwise marginal.
	This proves exactness on trees.

	For a loopy graph, let $\mathcal U$ and $\mathcal A$ denote its variable
	and pairwise-edge sets, respectively, and write
	\[
	p_\theta(\mathbf x)
	\propto
	\prod_{u\in\mathcal U}\psi_u(x_u)
	\prod_{(u,r)\in\mathcal A}\psi_{ur}(x_u,x_r).
	\]
	Let $\mathcal L$ be the local marginal polytope containing normalized,
	nonnegative beliefs satisfying
	\[
	\sum_{x_r}b_{ur}(x_u,x_r)=b_u(x_u),
	\qquad
	\sum_{x_u}b_{ur}(x_u,x_r)=b_r(x_r).
	\]
	The Bethe free energy is
	\begin{equation}
		\label{app:bethe_free_energy}
		\begin{aligned}
			F_{\mathrm B}(b)
			={}&
			-\sum_{u\in\mathcal U}
			\sum_{x_u}b_u(x_u)\log\psi_u(x_u)
			\\
			&-
			\sum_{(u,r)\in\mathcal A}
			\sum_{x_u,x_r}
			b_{ur}(x_u,x_r)\log\psi_{ur}(x_u,x_r)
			-
			H_{\mathrm B}(b),
			\\
			H_{\mathrm B}(b)
			={}&
			\sum_{(u,r)\in\mathcal A}H[b_{ur}]
			-
			\sum_{u\in\mathcal U}(d_u-1)H[b_u],
		\end{aligned}
	\end{equation}
	where $d_u$ is the degree of variable $u$.

	Introducing Lagrange multipliers for normalization and local
	consistency, the stationarity conditions of the constrained Bethe free
	energy yield
	\[
	m_{u\to r}(x_r)
	\propto
	\sum_{x_u}
	\psi_u(x_u)\psi_{ur}(x_u,x_r)
	\prod_{s\in\mathcal N(u)\setminus r}
	m_{s\to u}(x_u).
	\]
	This is exactly the sum-product update. Conversely, beliefs constructed
	from any positive BP fixed point satisfy the normalization and local
	consistency constraints and the stationary conditions of
	$F_{\mathrm B}$. Thus, positive LBP fixed points and interior stationary
	points of the constrained Bethe free energy correspond to each other
	\citep{yedidia2005constructing, wainwright2008graphical}.
\end{proof}

\paragraph{Connection to the maximin inner problem.}
The exact inner problem can be expressed in terms of globally realizable
marginals $\mu$ as
\[
\min_{\mu\in\mathcal M}
\left\{
S_\theta(\mathbf Y^*,\mathbf z^*)
-
\langle\theta,\mu\rangle
-
H(\mu)
\right\},
\]
where $\mathcal M$ is the exact marginal polytope and $H(\mu)$ is the
entropy of corresponding joint distribution. Both characterizing
$\mathcal M$ and evaluating the exact entropy are generally
intractable on loopy graphs.

The Bethe approximation replaces the exact marginal polytope
$\mathcal M$ by the tractable local polytope $\mathcal L$ and replaces
the exact entropy by $H_{\mathrm B}$. This gives the approximate inner
objective
\begin{equation}
	\label{app:bethe_inner_problem}
	\mathcal L_{\mathrm B}(\theta,b)
	=
	S_\theta(\mathbf Y^*,\mathbf z^*)
	-
	\langle\theta,b\rangle
	-
	H_{\mathrm B}(b),
	\qquad
	b\in\mathcal L.
\end{equation}
On a tree, $\mathcal M=\mathcal L$ and the Bethe entropy is exact;
therefore, Eq.~\eqref{app:bethe_inner_problem} recovers the original
inner problem. On a loopy graph, these substitutions yield an
approximation, and an LBP fixed point provides a stationary point of
the resulting Bethe objective rather than necessarily its global
optimum.

Consequently, the beliefs produced by converged LBP can be used as
approximations to the local marginals required by the maximin game:
\[
q_i^{(v)}\approx b_i^{(v)},\qquad
q_{ij}^{(v)}\approx b_{ij}^{(v)},\qquad
q_i^z\approx b_i^z,\qquad
q_{iz}^{(v)}\approx b_{iz}^{(v)}.
\]
This substitution is sufficient because the potential-dependent terms
of the maximin objective involve $q$ only through these singleton and
pairwise marginals. Each LBP iteration requires
\[
\mathcal O\!\Big(
|\mathcal Y|^2
\Big[
\sum_{v=1}^{V}|E^{(v)}|+NV
\Big]
\Big)
\]
operations, which is polynomial in the graph size and avoids explicit
enumeration of the exponentially large joint label space.
LBP is therefore exact for acyclic coupled graphs and constitutes a
Bethe variational approximation for cyclic graphs. On general loopy
graphs, convergence and marginal accuracy are not guaranteed; if LBP
does not converge, or converges to a poor Bethe stationary point, an
additional approximation error is introduced
\citep{murphy1999loopy}.

\section{Theoretical Analysis}
\label{app:proof_mv_spn}

This section states \hyperref[prop:mv_spn]{Proposition~1} in a precise form, proves it, and bounds how far the pseudomarginals can deviate from the exact marginals and likelihood of the coupled CRF when the graph contains cycles. The conditioning on $(\mathcal X,\mathcal E)$ is omitted throughout.

\paragraph{Notation.}
Let $\mathcal U$ denote the set of all label variables, i.e., the view-specific variables $y_i^{(v)}$ and the consensus variables $z_i$, and let $\mathcal A$ denote the set of pairwise factors in \hyperref[coupled_mv_crf]{Eq.~(8)} of the main text: one factor for each undirected intra-view edge $\{i,j\}\in E^{(v)}$ and one for each ego-net edge $(y_i^{(v)},z_i)$. Every factor appears exactly once in $\mathcal A$; when $E^{(v)}$ stores both directions of an edge, the two directed tables are merged into one (Appendix~\ref{app:calibration}).
For $s\in\mathcal U$ and $(s,t)\in\mathcal A$, let $q_s$ and $q_{st}$ be the corresponding node and edge pseudomarginals, let $\mathcal N(s)$ be the neighbors of $s$ in the graph $(\mathcal U,\mathcal A)$, and let $d_s=|\mathcal N(s)|$ be its degree. A joint configuration is written as $\mathbf x=(\mathbf Y,\mathbf z)\in\Omega:=\mathcal Y^{|\mathcal U|}$.
We call $\mathcal Q=\{q_s,q_{st}\}$ \emph{strictly positive} if all entries are positive, \emph{normalized} if every table sums to one, and \emph{locally consistent} if
\begin{equation}
	\label{app:local_consistency_constraints}
	\sum_{b\in\mathcal Y}q_{st}(a,b)=q_s(a),
	\qquad
	\sum_{a\in\mathcal Y}q_{st}(a,b)=q_t(b),
	\qquad
	\forall\,(s,t)\in\mathcal A,\ a,b\in\mathcal Y.
\end{equation}
With the potentials of \hyperref[prop:mv_spn]{Proposition~1}, $\theta_s=\log q_s$ and $\theta_{st}=\log r_{st}$ with $r_{st}(a,b):=q_{st}(a,b)/\big(q_s(a)\,q_t(b)\big)$, the coupled CRF becomes
\begin{equation}
	\label{app:canonical_crf_unified}
	p_\theta(\mathbf x)
	=
	\frac{1}{Z_\theta}
	\prod_{s\in\mathcal U}q_s(x_s)
	\prod_{(s,t)\in\mathcal A}r_{st}(x_s,x_t).
\end{equation}
For a forest $T\subseteq\mathcal A$, we define the \emph{forest reference}
\begin{equation}
	\label{app:forest_ref}
	q_T(\mathbf x)
	:=
	\prod_{s\in\mathcal U}q_s(x_s)
	\prod_{(s,t)\in T}r_{st}(x_s,x_t).
\end{equation}

\subsection{Proof of Proposition 1}
\label{app:proof_fixed_point}

\begin{lemma}[Forest reference]
	\label{lem:forest_ref}
	Let $\mathcal Q$ be strictly positive, normalized, and locally consistent, and let $T\subseteq\mathcal A$ be a forest. Then $q_T$ is a probability distribution on $\Omega$ whose node marginals are $q_s$ for every $s\in\mathcal U$ and whose edge marginals are $q_{st}$ for every $(s,t)\in T$.
\end{lemma}

\begin{proof}
	Let $s$ be a leaf of $T$ with neighbor $t$. Summing $q_T$ over $x_s$ replaces the two factors that involve $x_s$ by $\sum_{a}q_s(a)\,r_{st}(a,x_t)=\sum_{a}q_{st}(a,x_t)/q_t(x_t)=1$, by local consistency; summing over an isolated node gives $\sum_{a}q_s(a)=1$. Eliminating leaves one at a time therefore gives $\sum_{\mathbf x}q_T(\mathbf x)=1$. For the marginal of $s$, root its tree at $s$ and eliminate all other nodes from the leaves upward, which leaves $q_s(x_s)$. For $(s,t)\in T$, eliminating all nodes except $s$ and $t$ in the same way leaves $q_s(x_s)\,q_t(x_t)\,r_{st}(x_s,x_t)=q_{st}(x_s,x_t)$.
\end{proof}

\begin{proposition}[Proposition~1, restated]
	\label{prop:restated}
	Let $\mathcal Q$ be strictly positive, normalized, and locally consistent, and let $p_\theta$ be the coupled CRF in Eq.~\eqref{app:canonical_crf_unified}. Then:
	\begin{enumerate}[label=(\roman*),leftmargin=*,topsep=2pt,itemsep=1pt]
		\item the constant messages $m_{s\to t}\equiv1$ form a fixed point of sum-product belief propagation (BP) on $p_\theta$, and the beliefs at this fixed point are $b_s=q_s$ and $b_{st}=q_{st}$ for all $s\in\mathcal U$ and $(s,t)\in\mathcal A$;
		\item $\mathcal Q$ is a stationary point of the Bethe free energy $F_{\mathrm B}$ of $p_\theta$ on the local polytope, and $F_{\mathrm B}(\mathcal Q)=0$;
		\item if $(\mathcal U,\mathcal A)$ is a forest, then $Z_\theta=1$ and $\mathcal Q$ coincides with the exact node and edge marginals of $p_\theta$.
	\end{enumerate}
\end{proposition}

\begin{proof}
	\emph{(i)} Write $\psi_s=\exp\theta_s=q_s$ and $\psi_{st}=\exp\theta_{st}=r_{st}$. The sum-product update for the message from $s$ to $t$ is
	\begin{equation*}
		\widetilde m_{s\to t}(b)
		\propto
		\sum_{a\in\mathcal Y}\psi_s(a)\,\psi_{st}(a,b)
		\prod_{u\in\mathcal N(s)\setminus\{t\}}m_{u\to s}(a),
	\end{equation*}
	and the intra-view, view-to-consensus, and consensus-to-view updates in Eq.~\eqref{app:mv_lbp_updates} are instances of it. If all incoming messages are constant, then
	\begin{equation*}
		\widetilde m_{s\to t}(b)
		\propto
		\sum_{a\in\mathcal Y}q_s(a)\,\frac{q_{st}(a,b)}{q_s(a)\,q_t(b)}
		=
		\frac{1}{q_t(b)}\sum_{a\in\mathcal Y}q_{st}(a,b)
		=1
	\end{equation*}
	by local consistency, and the message from $t$ to $s$ is constant by the same argument applied to the rows of $q_{st}$. Since messages are defined up to a positive factor, constant messages form a fixed point. The beliefs at this fixed point are
	\begin{equation*}
		b_s(a)\propto\psi_s(a)=q_s(a),
		\qquad
		b_{st}(a,b)\propto\psi_s(a)\,\psi_t(b)\,\psi_{st}(a,b)=q_{st}(a,b),
	\end{equation*}
	and both right-hand sides are already normalized.

	\emph{(ii)} Substituting $\psi_s=q_s$ and $\psi_{st}=r_{st}$ into the Bethe free energy in Eq.~\eqref{app:bethe_free_energy} and using the local consistency of $b$ gives, for every $b$ in the local polytope,
	\begin{equation}
		\label{app:bethe_kl_form}
		F_{\mathrm B}(b)
		=
		\sum_{(s,t)\in\mathcal A}\mathrm{KL}(b_{st}\,\|\,q_{st})
		-
		\sum_{s\in\mathcal U}(d_s-1)\,\mathrm{KL}(b_s\,\|\,q_s).
	\end{equation}
	Hence $F_{\mathrm B}(\mathcal Q)=0$. At $b=\mathcal Q$, the gradient of each KL term with respect to its own table is the all-one table, so the gradient of $F_{\mathrm B}$ is constant on every table and vanishes along every direction that preserves normalization. Thus $\mathcal Q$ is a stationary point, in agreement with (i): positive BP fixed points are exactly the interior stationary points of the constrained Bethe free energy (Proposition~\ref{prop:bp_exact_bethe}; \citealp{yedidia2005constructing}). Since the Bethe approximation of $\log Z_\theta$ at a stationary point is $-F_{\mathrm B}$, it equals zero here, which is exact on forests by (iii).

	\emph{(iii)} If $(\mathcal U,\mathcal A)$ is a forest, take $T=\mathcal A$. Then $p_\theta\propto q_T$, and Lemma~\ref{lem:forest_ref} shows that $q_T$ is normalized. Hence $Z_\theta=1$, and $p_\theta=q_T$ has node marginals $q_s$ and edge marginals $q_{st}$.
\end{proof}

\subsection{Error Bounds on Graphs with Cycles}
\label{app:loopy_bounds}

On a graph with cycles, Proposition~\ref{prop:restated} identifies $\mathcal Q$ with a BP fixed point but not with the exact marginals of $p_\theta$. We bound the gap by comparing $p_\theta$ with a forest reference. Let $T\subseteq\mathcal A$ be a spanning forest. Comparing Eqs.~\eqref{app:canonical_crf_unified} and~\eqref{app:forest_ref} gives the exact representation
\begin{equation}
	\label{app:exact_tilt}
	p_\theta(\mathbf x)
	=
	\frac{q_T(\mathbf x)\exp\{H_T(\mathbf x)\}}{\mathbb E_{q_T}\big[\exp\{H_T\}\big]},
	\qquad
	H_T(\mathbf x):=\sum_{(s,t)\in\mathcal A\setminus T}\theta_{st}(x_s,x_t),
\end{equation}
so $p_\theta$ is an exponential tilt of $q_T$ by the potentials of the edges outside the forest. We measure the strength of these edges by
\begin{equation}
	\label{app:cycle_strength}
	S_T:=\sum_{(s,t)\in\mathcal A\setminus T}\operatorname{osc}(\theta_{st}),
	\qquad
	\operatorname{osc}(f):=\max f-\min f.
\end{equation}
Since the oscillation is subadditive, $\operatorname{osc}(H_T)\le S_T$. An edge contributes nothing to $S_T$ if and only if its table factorizes as $q_{st}=q_s\otimes q_t$.

\begin{lemma}[Bounded tilt]
	\label{lem:bounded_tilt_tv}
	Let $q$ be a probability distribution on a finite set $\Omega$, let $H:\Omega\to\mathbb R$ satisfy $\operatorname{osc}(H)\le S$, and let $p(\mathbf x)=q(\mathbf x)\exp\{H(\mathbf x)\}/\mathbb E_q[\exp\{H\}]$. Then
	\begin{equation}
		\label{app:bounded_tilt_tv}
		\mathrm{TV}(p,q)\le\tanh(S/4),
	\end{equation}
	and the bound is attained by a two-point distribution.
\end{lemma}

\begin{proof}
	Let $U=\exp\{H(\mathbf X)\}$ with $\mathbf X\sim q$, let $m$ and $M$ be the minimum and maximum of $\exp\{H\}$, and let $\nu=\mathbb E_q[U]\in[m,M]$. If $m=M$, then $p=q$. Otherwise,
	\begin{equation*}
		\mathrm{TV}(p,q)
		=
		\sum_{\mathbf x:\,p(\mathbf x)>q(\mathbf x)}\big(p(\mathbf x)-q(\mathbf x)\big)
		=
		\frac{\mathbb E_q\big[(U-\nu)_+\big]}{\nu}.
	\end{equation*}
	The convex function $u\mapsto(u-\nu)_+$ lies below its chord on $[m,M]$, i.e., $(u-\nu)_+\le\frac{M-\nu}{M-m}(u-m)$. Taking expectations gives
	\begin{equation*}
		\begin{aligned}
			\mathrm{TV}(p,q)
			&\le
			\frac{(M-\nu)(\nu-m)}{(M-m)\,\nu}
			\le
			\frac{(\sqrt M-\sqrt m)^2}{M-m}
			=
			\frac{\sqrt M-\sqrt m}{\sqrt M+\sqrt m}
			\\
			&=
			\tanh\!\Big(\frac{\log(M/m)}{4}\Big)
			\le
			\tanh\!\Big(\frac{S}{4}\Big),
		\end{aligned}
	\end{equation*}
	where the second inequality maximizes the concave function of $\nu$ at $\nu=\sqrt{mM}$, and the last one uses $\log(M/m)=\operatorname{osc}(H)\le S$. For $\Omega=\{\mathbf x_1,\mathbf x_2\}$ with $H(\mathbf x_1)=0$, $H(\mathbf x_2)=S$, and $q(\mathbf x_2)=1/(1+e^{S/2})$, all inequalities hold with equality.
\end{proof}

\begin{theorem}[Marginal error bound]
	\label{thm:loopy_marginal_bound}
	Let $\mathcal Q$ be strictly positive, normalized, and locally consistent, and let $T\subseteq\mathcal A$ be a spanning forest. Then
	\begin{equation}
		\label{app:loopy_marginal_bound}
		\mathrm{TV}(p_\theta,q_T)\le\tanh(S_T/4).
	\end{equation}
	Consequently, $\mathrm{TV}(p_{\theta,s},q_s)\le\tanh(S_T/4)$ for every $s\in\mathcal U$, and $\mathrm{TV}(p_{\theta,st},q_{st})\le\tanh(S_T/4)$ for every $(s,t)\in T$, where $p_{\theta,s}$ and $p_{\theta,st}$ denote the exact marginals of $p_\theta$.
\end{theorem}

\begin{proof}
	Apply Lemma~\ref{lem:bounded_tilt_tv} to Eq.~\eqref{app:exact_tilt} with $q=q_T$, $H=H_T$, and $S=S_T$. Marginalization does not increase the total variation distance, and by Lemma~\ref{lem:forest_ref} the marginals of $q_T$ are $q_s$ and, on $T$, $q_{st}$.
\end{proof}

\begin{theorem}[Conditional near-optimality of the likelihood]
	\label{thm:conditional_near_opt}
	Under the assumptions of Theorem~\ref{thm:loopy_marginal_bound}, let $\mathcal O\subseteq\Omega$ be a nonempty observation event, e.g., $\mathcal O=\{\mathbf x^*\}$ for fully observed labels or $\mathcal O=\{\mathbf x:\mathbf x_{\mathcal U_{\mathrm o}}=\mathbf x^*_{\mathcal U_{\mathrm o}}\}$ for labels observed on a subset $\mathcal U_{\mathrm o}\subseteq\mathcal U$. Let $\ell(\theta;\mathcal O):=-\log p_\theta(\mathcal O)$ and $\varepsilon_T(\mathcal O):=-\log q_T(\mathcal O)$. Then
	\begin{equation}
		\label{app:event_likelihood_bound}
		\big|\log p_\theta(\mathcal O)-\log q_T(\mathcal O)\big|\le S_T,
		\qquad\text{hence}\qquad
		0\le\ell(\theta;\mathcal O)-\ell^\star(\mathcal O)\le\varepsilon_T(\mathcal O)+S_T,
	\end{equation}
	where $\ell^\star(\mathcal O):=\inf_{\theta'\in\Theta}\ell(\theta';\mathcal O)$ for any parameter class $\Theta$ that contains $\theta$. For $\mathcal O=\{\mathbf x^*\}$,
	\begin{equation}
		\label{app:forest_proxy_bound}
		\varepsilon_T(\mathbf x^*)
		\le
		\sum_{(s,t)\in T}-\log q_{st}(x_s^*,x_t^*)
		+
		\sum_{s\in\mathcal U:\,d_s^T=0}-\log q_s(x_s^*),
	\end{equation}
	where $d_s^T$ is the degree of $s$ in $T$.
\end{theorem}

\begin{proof}
	Let $h_{\min}$ and $h_{\max}$ be the minimum and maximum of $H_T$, so that $h_{\max}-h_{\min}\le S_T$. By Eq.~\eqref{app:exact_tilt},
	\begin{equation*}
		p_\theta(\mathcal O)
		=
		\frac{\sum_{\mathbf x\in\mathcal O}q_T(\mathbf x)\exp\{H_T(\mathbf x)\}}{\mathbb E_{q_T}\big[\exp\{H_T\}\big]}
		\in
		\Big[q_T(\mathcal O)\,e^{h_{\min}-h_{\max}},\;q_T(\mathcal O)\,e^{h_{\max}-h_{\min}}\Big],
	\end{equation*}
	which gives the first inequality; strict positivity ensures that both probabilities are positive. It implies $\ell(\theta;\mathcal O)\le\varepsilon_T(\mathcal O)+S_T$, and the second inequality follows because $\theta\in\Theta$ and $\ell^\star(\mathcal O)\ge0$. For $\mathcal O=\{\mathbf x^*\}$, Eq.~\eqref{app:forest_ref} gives
	\begin{equation*}
		\varepsilon_T(\mathbf x^*)
		=
		\sum_{(s,t)\in T}-\log q_{st}(x_s^*,x_t^*)
		+
		\sum_{s\in\mathcal U}\big(1-d_s^T\big)\big(-\log q_s(x_s^*)\big).
	\end{equation*}
	Every term with $d_s^T\ge1$ is nonpositive, and dropping these terms yields Eq.~\eqref{app:forest_proxy_bound}.
\end{proof}

\begin{remark}[Scope of the guarantees]
	\label{rem:loopy_scope}
	\emph{(i) Choice of forest.} Both theorems hold for every spanning forest. The smallest $S_T$ is attained by a maximum-weight spanning forest with edge weights $\operatorname{osc}(\theta_{st})$, which Kruskal's algorithm finds, and every edge belongs to some spanning forest, so the edge bound extends to all of $\mathcal A$. The bounds depend only on $\mathcal Q$, and for partially observed labels $\varepsilon_T(\mathcal O)$ is computed exactly by sum-product on $T$.

	\emph{(ii) Relation to the proxy objective.} The right-hand side of Eq.~\eqref{app:forest_proxy_bound} consists of cross-entropy terms of the proxy objective (\hyperref[mv_proxy_objective]{Eq.~(12)} of the main text with $d$ the cross-entropy; Appendix~\ref{app:training_objective}), restricted to the edges of $T$ and the isolated nodes of $T$ and evaluated at $\mathcal Q$. Pseudomarginals that fit the observed labels well therefore make $\varepsilon_T$ small.
\end{remark}

\section{Training and Inference Details}
\label{app:training_inference}

\subsection{Training Objective}
\label{app:training_objective}

\hyperref[mv_proxy_objective]{Eq.~(12)} of the main text writes the proxy objective with a generic divergence $d$. In our implementation, $d$ is the cross-entropy with label smoothing $0.05$, each term is averaged over its supervised set and over views, and the two edge terms are down-weighted:
\begin{equation}
	\label{app:proxy_impl}
	\mathcal L_{\mathrm{proxy}}
	=
	\mathcal L_{\mathrm{node}}
	+\mathcal L_{\mathrm{cons}}
	+\lambda_{\mathrm e}\big(\mathcal L_{\mathrm{intra}}+\mathcal L_{\mathrm{inter}}\big),
	\qquad
	\lambda_{\mathrm e}=0.5.
\end{equation}
Here, $\mathcal L_{\mathrm{node}}$ and $\mathcal L_{\mathrm{cons}}$ fit $q_i^{(v)}$ and $q_i^z$ to $y_i^*$ on training nodes, $\mathcal L_{\mathrm{inter}}$ fits $q_{iz}^{(v)}$ to $(y_i^*,y_i^*)$ on training nodes, and $\mathcal L_{\mathrm{intra}}$ fits $q_{ij}^{(v)}$ to $(y_i^*,y_j^*)$ on the intra-view edges whose endpoints are both training nodes.

\paragraph{Local consistency regularization.}
\hyperref[prop:mv_spn]{Proposition~1} assumes locally consistent pseudomarginals. To encourage this property during training, we add a soft penalty,
\begin{equation}
	\label{app:total_objective}
	\mathcal L=\mathcal L_{\mathrm{proxy}}+\mu\,\mathcal L_{\mathrm{LC}},
	\qquad
	\mu=0.01,
\end{equation}
where $\mathcal L_{\mathrm{LC}}$ is the mean squared error between the endpoint marginals of each edge table and the corresponding node pseudomarginals:
\begin{equation}
	\label{app:lc_regularizer}
	\begin{aligned}
		\mathcal{L}_{\mathrm{LC}} = \frac{1}{4V|\mathcal{Y}|}\sum_{v=1}^{V}\Bigg[
		&\frac{1}{|E^{(v)}|}\sum_{(i,j)\in E^{(v)}}\sum_{a\in\mathcal{Y}}
		\Big(\sum_{b\in\mathcal{Y}} q_{ij}^{(v)}(a,b) - q_i^{(v)}(a)\Big)^2 \\
		&+ \frac{1}{|E^{(v)}|}\sum_{(i,j)\in E^{(v)}}\sum_{b\in\mathcal{Y}}
		\Big(\sum_{a\in\mathcal{Y}} q_{ij}^{(v)}(a,b) - q_j^{(v)}(b)\Big)^2 \\
		&+ \frac{1}{N}\sum_{i=1}^{N}\sum_{a\in\mathcal{Y}}
		\Big(\sum_{c\in\mathcal{Y}} q_{iz}^{(v)}(a,c) - q_i^{(v)}(a)\Big)^2 \\
		&+ \frac{1}{N}\sum_{i=1}^{N}\sum_{c\in\mathcal{Y}}
		\Big(\sum_{a\in\mathcal{Y}} q_{iz}^{(v)}(a,c) - q_i^z(c)\Big)^2
		\Bigg].
	\end{aligned}
\end{equation}
Here, $E^{(v)}$ contains both directions of every intra-view edge. The penalty requires no labels and is applied to all nodes and edges. We optimize the squared error for its smoothness and measure consistency with the endpoint total variation $\mathrm{TV}(u,w)=\frac12\sum_{a\in\mathcal Y}|u(a)-w(a)|$, i.e., the probability mass that must be moved to make two endpoint distributions agree. The calibration in Appendix~\ref{app:calibration} then makes $\mathcal Q$ exactly locally consistent.

\subsection{Local Consistency Calibration}
\label{app:calibration}

After training, we calibrate the edge tables so that $\mathcal Q$ satisfies the assumptions of \hyperref[prop:mv_spn]{Proposition~1} exactly. The calibration keeps all node pseudomarginals fixed and adjusts only the edge tables. It requires neither labels nor gradient updates, and it preserves all predictions.

\paragraph{Canonical edge tables.}
Each undirected intra-view edge $\{i,j\}$ with $i<j$ enters once, with the merged table $\frac12\big(q_{ij}^{(v)}+(q_{ji}^{(v)})^{\top}\big)$; self-loops are removed. Ego-net tables are used as trained. For an edge $e=(s,t)$, let $q_e$ denote the resulting strictly positive table and $q_s,q_t$ its fixed node targets.

\paragraph{Fixed-node IPF.}
Iterative proportional fitting (IPF) alternately rescales the rows and the columns of $q_e$:
\begin{equation}
	\label{app:ipf_updates}
	q_e(a,b) \leftarrow q_e(a,b)\frac{q_s(a)}{\sum_{b'\in\mathcal{Y}} q_e(a,b')},
	\qquad
	q_e(a,b) \leftarrow q_e(a,b)\frac{q_t(b)}{\sum_{a'\in\mathcal{Y}} q_e(a',b)}.
\end{equation}
Both updates preserve positivity and the odds ratios of $q_e$. We stop when the largest endpoint TV falls below $10^{-8}$, or after $1{,}000$ iterations, and denote the result by $q_e^{\mathrm{ipf}}$.

\paragraph{Feasibility projection.}
A finite projection then removes any remaining residual. It scales down the rows and then the columns whose mass exceeds the target, and distributes the remaining deficit with a rank-one correction:
\begin{equation}
	\label{app:feasibility_proj}
	\begin{aligned}
		q_e'(a,b) &= q_e^{\mathrm{ipf}}(a,b)\min\!\left(1, \frac{q_s(a)}{\sum_{b'\in\mathcal{Y}} q_e^{\mathrm{ipf}}(a,b')}\right), \\
		q_e''(a,b) &= q_e'(a,b)\min\!\left(1, \frac{q_t(b)}{\sum_{a'\in\mathcal{Y}} q_e'(a',b)}\right), \\
		q_e^{\mathrm{cal}}(a,b) &= q_e''(a,b) + \frac{r_e(a)\,s_e(b)}{\sum_{a'\in\mathcal{Y}} r_e(a')},
	\end{aligned}
\end{equation}
where $r_e(a)=q_s(a)-\sum_{b}q_e''(a,b)\ge0$ and $s_e(b)=q_t(b)-\sum_{a}q_e''(a,b)\ge0$ have equal totals (if both are zero, $q_e^{\mathrm{cal}}=q_e''$). Every row of $q_e^{\mathrm{cal}}$ sums to $q_s(a)$, every column sums to $q_t(b)$, and all entries remain positive.

The calibrated set $\mathcal Q^{\mathrm{cal}}=\{q_i^{(v)},q_i^z,q_{ij}^{(v),\mathrm{cal}},q_{iz}^{(v),\mathrm{cal}}\}$ is therefore strictly positive, normalized, and locally consistent. By Proposition~\ref{prop:restated}, it is a BP fixed point of the coupled CRF built from it, and the consensus beliefs at this fixed point are $q_i^z$. Predictions are $\hat y_i=\arg\max_{c}q_i^z(c)$.

\paragraph{Verification.}
Table~\ref{tab:app_local_consistency} reports the endpoint residuals before and after calibration and verifies the fixed-point property. The trained tables have mean endpoint TVs of $4.3\%$--$30.8\%$ on intra-view edges and $2.1\%$--$29.2\%$ on ego-net edges. Calibration reduces the largest endpoint TV to $4.4\times10^{-16}$, with the projection completing the edges on which IPF stops before reaching the tolerance. Sum-product BP from uniform messages on the calibrated CRF stops after one iteration, its node beliefs match $\mathcal Q^{\mathrm{cal}}$ up to $2.7\times10^{-13}$ in TV, and its predictions coincide with $\hat y_i$.

\begin{table}[t]
	\centering
	\caption{Local consistency before and after calibration. \emph{Before}: mean endpoint TV (\%) of the trained intra-view and ego-net tables. \emph{After}: largest endpoint TV over all edges. \emph{BP}: largest TV between the node beliefs of sum-product BP on the calibrated CRF and $\mathcal Q^{\mathrm{cal}}$; BP stops after one iteration and leaves all predictions unchanged.}
	\label{tab:app_local_consistency}
	\small
	\setlength{\tabcolsep}{7pt}
	\renewcommand{\arraystretch}{1.12}
	\begin{tabular}{l|cc|c|c}
		\toprule
		\multirow{2}{*}{Dataset}
		& \multicolumn{2}{c|}{Before (\%)}
		& After
		& BP \\
		& Intra & Ego & Max endpoint TV & Max belief TV \\
		\midrule
		ALOI     &  5.81 &  2.08 & $3.14\times 10^{-16}$ & $9.09\times 10^{-15}$ \\
		COIL     & 12.00 &  4.52 & $3.74\times 10^{-16}$ & $8.05\times 10^{-15}$ \\
		NUS-WIDE & 18.16 &  9.42 & $2.73\times 10^{-16}$ & $2.44\times 10^{-14}$ \\
		Scene15  & 24.18 & 14.70 & $4.01\times 10^{-16}$ & $3.22\times 10^{-14}$ \\
		YouTube  & 25.31 & 15.97 & $2.96\times 10^{-16}$ & $1.86\times 10^{-14}$ \\
		\midrule
		ACM      & 11.28 &  8.08 & $1.94\times 10^{-16}$ & $1.61\times 10^{-13}$ \\
		AMiner   &  4.34 &  3.01 & $2.27\times 10^{-16}$ & $1.47\times 10^{-14}$ \\
		DBLP     & 19.38 &  9.42 & $2.36\times 10^{-16}$ & $1.76\times 10^{-14}$ \\
		FreeBase & 17.39 & 13.99 & $2.22\times 10^{-16}$ & $2.74\times 10^{-13}$ \\
		Yelp     &  5.81 &  4.61 & $1.96\times 10^{-16}$ & $1.25\times 10^{-14}$ \\
		\midrule
		BRCA     & 19.60 & 13.10 & $2.50\times 10^{-16}$ & $1.04\times 10^{-14}$ \\
		CDRD     &  8.81 &  6.28 & $1.60\times 10^{-16}$ & $5.36\times 10^{-15}$ \\
		GBMLGG   & 30.78 & 29.17 & $1.92\times 10^{-16}$ & $8.72\times 10^{-15}$ \\
		TCGA     & 21.27 & 11.78 & $4.37\times 10^{-16}$ & $6.49\times 10^{-14}$ \\
		UCEC     & 13.10 & 12.50 & $1.98\times 10^{-16}$ & $1.01\times 10^{-14}$ \\
		\bottomrule
	\end{tabular}
\end{table}

\subsection{Pseudocode}
\label{app:pseudocode}

Algorithm~\ref{alg:mv_spn} summarizes training, calibration, and prediction. The model first constructs the cross-view ego-nets. In each epoch, it projects the features of every view into a shared latent space, and each layer performs intra-view encoding, fuses the views into consensus representations, and performs inter-view encoding over the ego-nets. Four heads predict the view-node, consensus-node, intra-view edge, and ego-net edge pseudomarginals, which are trained with Eq.~\eqref{app:total_objective}. After training, the edge tables are calibrated (Appendix~\ref{app:calibration}), and predictions are read from the consensus pseudomarginals, which equal the consensus beliefs at the BP fixed point of the resulting CRF.

\begin{algorithm}[!htb]
	\caption{\method: training, calibration, and prediction}
	\label{alg:mv_spn}
	\begin{algorithmic}[1]
		\REQUIRE Features $\mathcal X=\{\mathbf X^{(v)}\}_{v=1}^{V}$; graphs $\mathcal G=\{G^{(v)}\}_{v=1}^{V}$; training labels $\mathbf y^*$; epochs $T$; layers $L$; weights $\lambda_{\mathrm e}$ and $\mu$
		\ENSURE Predictions $\hat{\mathbf y}$; calibrated pseudomarginals $\mathcal Q^{\mathrm{cal}}$
		\STATE Construct $E^{\mathrm{ego}}\leftarrow\{(y_i^{(v)},z_i)\mid i=1,\ldots,N,\ v=1,\ldots,V\}$ and initialize the parameters $\omega$
		\FOR{$t=1$ to $T$}
		\STATE Projection: $\mathbf H_0^{(v)}\leftarrow\operatorname{Linear}^{(v)}(\mathbf X^{(v)})$ for $v=1,\ldots,V$
		\FOR{$l=1$ to $L$}
		\STATE Intra-view encoding: $\overline{\mathbf H}_l^{(v)}\leftarrow\operatorname{Encoder}_{\mathrm{intra}}^{(l,v)}(\mathbf H_{l-1}^{(v)},G^{(v)})$ for $v=1,\ldots,V$
		\STATE Multi-view fusion: $\overline{\mathbf H}_l^z\leftarrow\mathcal F(\overline{\mathbf H}_l^{(1)},\ldots,\overline{\mathbf H}_l^{(V)})$
		\STATE Inter-view encoding: $(\{\mathbf H_l^{(v)}\}_{v=1}^{V},\mathbf H_l^z)\leftarrow\operatorname{Encoder}_{\mathrm{inter}}^{(l)}(\{\overline{\mathbf H}_l^{(v)}\}_{v=1}^{V},\overline{\mathbf H}_l^z,E^{\mathrm{ego}})$
		\ENDFOR
		\STATE Predict $q_i^{(v)}$, $q_i^z$, $q_{ij}^{(v)}$, and $q_{iz}^{(v)}$ from $\mathbf H_L^{(v)}$ and $\mathbf H_L^z$ with the heads $\psi$ (\hyperref[mv_heads]{Eq.~(11)} of the main text)
		\STATE Update: $\omega\leftarrow\omega-\eta\nabla_{\omega}\big(\mathcal L_{\mathrm{proxy}}+\mu\,\mathcal L_{\mathrm{LC}}\big)$ (Eqs.~\eqref{app:proxy_impl}--\eqref{app:lc_regularizer})
		\ENDFOR
		\STATE Calibration: $q_e^{\mathrm{cal}}\leftarrow\operatorname{Project}\big(\operatorname{IPF}(q_e;q_s,q_t)\big)$ for each canonical edge $e$ (Eqs.~\eqref{app:ipf_updates}--\eqref{app:feasibility_proj})
		\STATE Prediction: $\hat y_i\leftarrow\arg\max_{c}q_i^z(c)$ for $i=1,\ldots,N$, the consensus beliefs at the BP fixed point
		\RETURN $\hat{\mathbf y}$, $\mathcal Q^{\mathrm{cal}}$
	\end{algorithmic}
\end{algorithm}

\FloatBarrier
\section{Experimental Setup}
\label{app:experimental_setup}

\subsection{Dataset Details}
\label{app:dataset_details}

\paragraph{Multi-omics datasets.}
We evaluate widely used multi-omics datasets spanning cancer subtype and pan-cancer classification tasks, with their statistics summarized in Table~\ref{tab:cancer_datasets}:
\begin{itemize}
	\item \textbf{BRCA} is used for PAM50 subtype classification of breast invasive carcinoma. It comprises three omics views---mRNA expression, copy number variation (CNV), and reverse-phase protein array (RPPA)---and contains 511 samples from four subtypes: Luminal A, Luminal B, triple-negative breast cancer, and HER2-positive breast cancer.

	\item \textbf{CDRD}, derived from COADREAD, is used to classify colon adenocarcinoma and rectum adenocarcinoma. It comprises three omics views---DNA methylation, miRNA expression, and mRNA expression---and contains 332 samples from two classes: COAD and READ.

	\item \textbf{GBMLGG} is used for glioma subtype classification. It comprises three omics views---DNA methylation, miRNA expression, and mRNA expression---and contains 511 samples from three subtypes: AST, ODG, and OAC.

	\item \textbf{TCGA} is used for pan-cancer classification by integrating RNA sequencing (RNA-seq) and CNV data. The CNV data are processed with GISTIC2, and the RNA-seq data are normalized to mitigate batch effects. After filtering, the dataset contains 9,664 samples from 28 cancer types.

	\item \textbf{UCEC} is used for subtype classification of uterine corpus endometrial carcinoma. It comprises three omics views---DNA methylation, miRNA expression, and mRNA expression---and contains 430 samples from three subtypes: EEA, SEA, and MSEAC.
\end{itemize}
\begin{table}[!htb]
	\centering
	\small
	\caption{Statistics of the multi-omics datasets.}
	\label{tab:cancer_datasets}
	\setlength{\tabcolsep}{5pt}
	\renewcommand{\arraystretch}{1.2}
	\begin{tabular}{l c p{0.48\columnwidth} c}
		\toprule
		Dataset & \# Samples & View Dimensions & \# Classes \\
		\midrule
		BRCA
		& 511
		& mRNA: 1,000; CNV: 1,000; RPPA: 223
		& 4 \\
		CDRD
		& 332
		& DNA methylation: 2,000; miRNA: 420; mRNA: 2,000
		& 2 \\
		GBMLGG
		& 511
		& DNA methylation: 2,000; miRNA: 548; mRNA: 2,000
		& 3 \\
		TCGA
		& 9,664
		& RNA-seq: 17,944; CNV: 17,944
		& 28 \\
		UCEC
		& 430
		& DNA methylation: 2,000; miRNA: 554; mRNA: 2,000
		& 3 \\
		\bottomrule
	\end{tabular}
\end{table}

\paragraph{Heterogeneous graph datasets.}
We evaluate representative heterogeneous graph datasets, with their statistics summarized in Table~\ref{tab:heterogeneous_datasets}:
\begin{itemize}
	\item \textbf{ACM} is a citation network constructed from conference publications. It contains three node types: papers (P), authors (A), and subjects (S). Papers are assigned to one of three classes---database, wireless communication, or data mining---and their attributes are derived from keywords. We construct two graph views using the meta-paths \{PAP, PSP\}.

	\item \textbf{AMiner} is an academic heterogeneous graph with three node types---papers (P), authors (A), and references (R)---and four directed edge types: PA, AP, PR, and RP. Paper categories serve as class labels. We construct two graph views using the meta-paths \{PAP, PRP\}.

	\item \textbf{DBLP} is derived from the DBLP citation network and contains four node types: authors (A), papers (P), terms (T), and conferences (C). Nodes are represented by 334-dimensional attributes, and author categories serve as class labels. We construct three graph views using the meta-paths \{APA, APCPA, APTPA\}.

	\item \textbf{FreeBase} is a subset of the FreeBase knowledge graph containing entities of multiple semantic types, including movies (M), actors (A), directors (D), and writers (W). We construct three graph views using the meta-paths \{MAM, MDM, MWM\}.

	\item \textbf{Yelp} is derived from a merchant-review platform and contains four node types: businesses (B), users (U), services (S), and levels (L). Business categories serve as class labels. We construct three graph views using the meta-paths \{BUB, BSB, BLB\}.
\end{itemize}
\begin{table}[t]
	\centering
	\small
	\caption{Statistics of the heterogeneous graph datasets.}
	\label{tab:heterogeneous_datasets}
	\setlength{\tabcolsep}{5pt}
	\renewcommand{\arraystretch}{1.2}
	\begin{tabular}{l c c c >{\raggedright\arraybackslash}p{0.23\columnwidth} c}
		\toprule
		Dataset & \# Nodes & \# Features & \# Views & Meta-Paths & \# Classes \\
		\midrule
		ACM
		& 8,916
		& 1,870
		& 2
		& PAP; PSP
		& 3 \\
		AMiner
		& 55,783
		& 128
		& 2
		& PAP; PRP
		& 3 \\
		DBLP
		& 27,194
		& 334
		& 3
		& APA; APCPA; APTPA
		& 4 \\
		FreeBase
		& 43,854
		& 3,492
		& 3
		& MAM; MDM; MWM
		& 4 \\
		Yelp
		& 3,913
		& 2,614
		& 3
		& BUB; BSB; BLB
		& 3 \\
		\bottomrule
	\end{tabular}
\end{table}

\paragraph{Multi-view datasets.}
We evaluate widely used benchmark datasets for multi-view classification, with their statistics summarized in Table~\ref{tab:multiview_datasets}:
\begin{itemize}
	\item \textbf{ALOI} contains object images captured under varying illumination conditions and viewing angles. Each sample is represented by four visual feature views: a 64-dimensional RGB color histogram, a 64-dimensional HSV color histogram, a 77-dimensional color-similarity descriptor, and a 13-dimensional Haralick texture descriptor. The dataset contains 1,079 samples from 10 classes.

	\item \textbf{COIL} consists of 1,440 object images from 20 classes. Each image is represented by four feature views with dimensions 1,024, 44, 4,096, and 576, respectively.

	\item \textbf{NUS-WIDE} is a processed subset of the original NUS-WIDE web image database for cross-modal learning. It contains 20,000 images from 8 classes, where each image is associated with 8 tags on average. Following common preprocessing, we use two modalities, \textit{i.e.}, 100-dimensional visual features and 100-dimensional textual features.

	\item \textbf{Scene15} contains 4,485 images from 15 indoor and outdoor scene categories. We use three feature views: 1,800-dimensional local binary pattern (LBP) features, 1,180-dimensional pyramid histogram of visual words (PHOW) features, and 1,240-dimensional census transform histogram (CENTRIST) features.

	\item \textbf{YouTube} consists of 2,000 videos from 10 classes. Each sample is represented by six audio and visual feature views: 2,000-dimensional mel-frequency cepstral coefficient (MFCC) features, 1,024-dimensional spectrogram features, 64-dimensional volume features, a 512-dimensional histogram of cuboids, a 64-dimensional histogram of motion estimates, and 647-dimensional histogram-of-oriented-gradients features.
\end{itemize}
\begin{table}[t]
	\centering
	\small
	\caption{Statistics of the multi-view datasets.}
	\label{tab:multiview_datasets}
	\setlength{\tabcolsep}{5pt}
	\renewcommand{\arraystretch}{1.2}
	\begin{tabular}{l c c >{\raggedright\arraybackslash}p{0.3\columnwidth} c}
		\toprule
		Dataset & \# Samples & \# Views & View Dimensions & \# Classes \\
		\midrule
		ALOI
		& 1,079
		& 4
		& 64 / 64 / 77 / 13
		& 10 \\
		COIL
		& 1,440
		& 4
		& 1,024 / 44 / 4,096 / 576
		& 20 \\
		NUS-WIDE
		& 20,000
		& 2
		& 100 / 100
		& 8 \\
		Scene15
		& 4,485
		& 3
		& 1,800 / 1,180 / 1,240
		& 15 \\
		YouTube
		& 2,000
		& 6
		& 2,000 / 1,024 / 64 / 512 / 64 / 647
		& 10 \\
		\bottomrule
	\end{tabular}
\end{table}

\subsection{Baseline Details}
\label{app:baseline_details}

\paragraph{Multi-omics cancer subtyping.}
We compare our method with representative baselines:
\begin{itemize}
	\item \textbf{SVM} learns a maximum-margin decision boundary for classification.
	\item \textbf{Random Forest} performs classification by aggregating an ensemble of decision trees trained with randomized sample and feature selection.
	\item \textbf{DeepMO} \citep{lin2020classifying} uses deep neural networks to integrate multi-omics data for breast cancer subtype classification.
	\item \textbf{MOGONET} \citep{wang2021mogonet} employs graph convolutional networks to jointly learn omics-specific representations and cross-omics correlations.
	\item \textbf{MoGCN} \citep{li2022mogcn} combines autoencoder-based feature extraction, similarity network fusion, and graph convolutional networks for multi-omics integration and cancer subtype classification.
	\item \textbf{Moanna} \citep{lupat2023moanna} integrates multi-omics data using a semi-supervised autoencoder and a multi-task learning network for breast cancer subtype prediction.
	\item \textbf{MOSGAT} \citep{wu2024mosgat} uses modality-specific graph attention networks and cross-modal attention to capture intra- and inter-omics dependencies.
\end{itemize}

\paragraph{Heterogeneous graph learning.}
We compare our method with representative baselines:
\begin{itemize}
	\item \textbf{HAN} \citep{wang2019heterogeneous} hierarchically aggregates information through node-level attention over meta-path-based neighbors and semantic-level attention over meta-paths, yielding interpretable node representations.
	\item \textbf{DMGI} \citep{park2020unsupervised} applies a contrastive objective between the original and corrupted graphs for each meta-path and uses consensus regularization to integrate node representations across meta-paths.
	\item \textbf{MRGCN} \citep{huang2020mr} performs multidimensional graph convolution using Laplacian tensor eigendecomposition and generalized tensor products, supporting arbitrary unitary transforms for multi-relational node classification.
	\item \textbf{SSDCM} \citep{mitra2021semi} learns structure-aware representations of multiplex networks by maximizing mutual information between local node representations and contextualized global graph summaries.
	\item \textbf{MHGCN} \citep{yu2022multiplex} captures heterogeneous meta-path interactions of varying lengths through multilayer convolutional aggregation, integrating multi-relational structure and attribute semantics for unsupervised and semi-supervised learning.
	\item \textbf{HMGE} \citep{abdous2023hierarchical} combines hierarchical aggregation, nonlinear dimensional interactions, and mutual information maximization to uncover latent structure in high-dimensional multiplex graphs without supervision.
	\item \textbf{AMOGCN} \citep{chen2024attributed} constructs a fused multi-order adjacency matrix and automatically identifies informative multi-hop meta-paths under the guidance of node semantics.
	\item \textbf{Hetero$^2$Net} \citep{li2025heterophily} captures meta-path-based heterophily through masked meta-path prediction and masked label prediction, improving node classification across different levels of homophily and heterophily.
\end{itemize}

\paragraph{Multi-view classification.}
We compare our method with representative baselines:
\begin{itemize}
	\item \textbf{Co-GCN} \citep{li2020co} combines graph convolutional networks with co-training and adaptively integrates view-specific graph Laplacians to exploit complementary structural information.
	\item \textbf{PDMF} \citep{xu2023progressive} adopts a two-stage strategy: pre-training captures cross-view consistency and complementarity through auxiliary representation decoding, while fine-tuning learns a robust mapping from input data to a comprehensive representation.
	\item \textbf{LGCN-FF} \citep{chen2023learnable} first learns representations from heterogeneous views and then improves graph fusion using learnable weights and parameterized activation functions.
	\item \textbf{ECMGD} \citep{lu2024towards} uses energy-constrained graph diffusion to facilitate intra- and inter-view feature propagation toward globally consistent representations.
	\item \textbf{TUNED} \citep{huang2025trusted} combines local and global neighborhood structures with evidential learning and Markov random fields for uncertainty-aware multi-view classification.
	\item \textbf{FUML} \citep{duan2025deep} uses possibility and necessity measures to estimate class credibility and mitigates cross-view conflicts through reliable multi-view fusion.
	\item \textbf{KAMSSM} \citep{liao2026static} models knowledge-aware multi-view dynamics through node behavior selection and directional inter-view diffusion, reducing interference from low-quality views.
	\item \textbf{CurvFlow} \citep{huang2026multi} is a curvature-aware continuous fusion framework that models intra- and inter-view dependencies with multi-view neural flows, enabling dynamic feature evolution over graph topologies.
\end{itemize}

\subsection{Implementation Details of Network Architectures}
\label{app:encoder_architectures}

\method supports a broad range of neural encoder architectures. We instantiate MLP, GCN, GAT, and Transformer backbones. Each backbone can be used for both intra-view and inter-view representation learning. The two encoders can be configured independently, while the projection, fusion, and prediction modules remain unchanged across backbone variants.

For each view, raw features of dimension $d_v$ are projected into a shared $H$-dimensional latent space using a view-specific two-layer MLP. The projector has an intermediate dimension of $512$ and an input dropout rate of $0.05$. Each \method layer comprises three stages: intra-view encoding, multi-view fusion for constructing consensus representations, and inter-view encoding over cross-view ego-nets. The fusion operator supports mean pooling, sum pooling, learnable weighting, attention-based fusion, and feature concatenation. Attention-based fusion is used by default. All views use the same architectural configuration, while their intra-view encoder parameters remain view-specific.

\paragraph{MLP.}
The MLP encoder independently transforms each sample or ego-net token without using graph connectivity. It contains two linear layers with an expansion ratio of $2$, first mapping the hidden representation from $H$ to $2H$ and then projecting it back to $H$. For inter-view encoding, the view-specific and consensus tokens are processed independently. This variant therefore provides a non-interacting backbone for evaluating the contribution of relational encoding.

\paragraph{GCN.}
The GCN encoder contains a single weighted graph convolutional layer with symmetric degree normalization and unit-weight self-loops. For intra-view encoding, an independent GCN is applied to each view-specific graph $G^{(v)}$. For inter-view encoding, the representations are organized into disjoint bidirectional star graphs, in which the consensus node $z_i$ is connected to all view-specific representations of sample $i$.

\paragraph{GAT.}
The GAT encoder contains a single graph attention layer and operates on the same intra-view graphs and cross-view star graphs as the GCN. The original edge weights multiplicatively modulate the unnormalized attention scores, preserving view-specific similarity information during neighborhood aggregation. We use four attention heads, concatenate their outputs, and project the resulting representation back to the shared dimension $H$. The attention dropout rate is set to $0.1$, and the negative slope of LeakyReLU is set to $0.2$.

\paragraph{Transformer.}
The Transformer encoder uses a single pre-normalized layer. For intra-view encoding, all $N$ samples from a given view are treated as one sequence, allowing global interactions among samples. For inter-view encoding, each sample forms an independent sequence containing its $V$ view-specific representations and one consensus token. The encoder uses four attention heads and a feed-forward dimension of $512$. Because the tokens represent unordered sets rather than sequential signals, no positional encoding or attention mask is applied.

\paragraph{Shared Configuration.}
The shared latent dimension is $H=256$, and two \method layers are stacked. The encoder dropout rate is set to $0.2$. GELU activation, LayerNorm, and residual connections are used. All linear transformations are initialized using Kaiming normal initialization with zero biases, while the GAT attention parameters use Xavier uniform initialization. These settings are fixed across all experiments.

\section{Additional Experimental Results}
\label{app:additional_results}

\subsection{Additional Toy Examples}
\label{app:toy_examples}

\begin{figure}[h]
\centering

\begin{subfigure}[t]{0.5\linewidth}
	\centering
	\includegraphics[width=\linewidth]{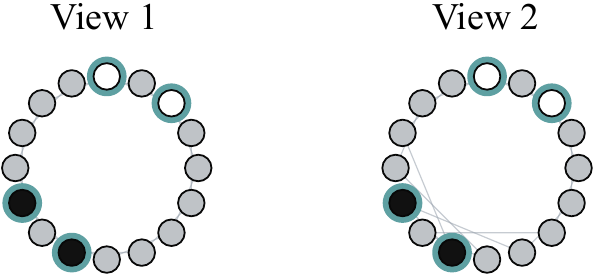}
	\caption{Input views.}
	\label{fig:toy_input}
\end{subfigure}

\vspace{0.3em}

\begin{subfigure}[t]{0.5\linewidth}
	\centering
	\includegraphics[width=\linewidth]{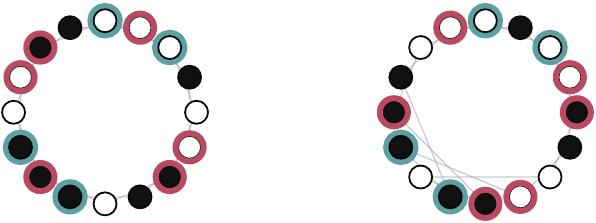}
	\caption{Unary predictions.}
	\label{fig:toy_unary}
\end{subfigure}

\vspace{0.3em}

\begin{subfigure}[t]{0.5\linewidth}
	\centering
	\includegraphics[width=\linewidth]{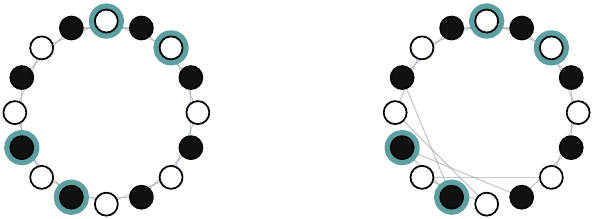}
	\caption{\method predictions.}
	\label{fig:toy_mnsp}
\end{subfigure}

\caption{
	View-wise prediction results on a partially labeled two-view cyclic graph.
	Black and white denote the two classes, gray denotes unknown labels, \textcolor[HTML]{5EA0A2}{green} rings highlight observed labels, and \textcolor[HTML]{B84B63}{red} rings indicate incorrect predictions.
	(\subref{fig:toy_input}) The two input views.
	(\subref{fig:toy_unary}) Unary predicts each view independently, disagreeing on unknown nodes.
	(\subref{fig:toy_mnsp}) \method correctly predicts all unknown labels in both views with no cross-view disagreement.
}
\label{fig:app_toy_example}
\end{figure}

In the main text, we compare only the final predictions produced by Unary and \method.
Figure~\ref{fig:app_toy_example} provides a complementary view-wise comparison to examine both prediction accuracy and cross-view consistency.
We construct a two-view graph with 16 nodes and two balanced classes, where the labels alternate as $y_i=i\bmod 2$ and four nodes, two from each class, are observed.
For each unknown node, we define a binary nuisance variable
$r_i=\lfloor i/2\rfloor\bmod 2$ and construct complementary one-hot features as
$\mathbf{x}_i^{(1)}=\operatorname{onehot}(r_i)$ and
$\mathbf{x}_i^{(2)}=\operatorname{onehot}(1-r_i)$.
For the observed nodes, the features in both views are set to the one-hot encoding of their labels.
Each view contains two class-homophilous cycles, one for each class.

To isolate the effect of structured output modeling, Unary and \method use the same view-specific MLP architecture.
Unary makes predictions independently for each view, whereas \method additionally models intra-view and cross-view label dependencies through its pairwise potentials.
The observed labels are clamped during structured inference.
As shown in Figure~\ref{fig:toy_unary}, the complementary features cause Unary to produce conflicting predictions across views, with $50\%$ accuracy in each view and $100\%$ disagreement on the unknown nodes.
In contrast, \method jointly recovers all unknown labels and produces globally consistent predictions across both views, as shown in Figure~\ref{fig:toy_mnsp}.

\subsection{Output Consistency Analysis}
\label{app:real_output_consistency}

Structured prediction aims at outputs that are consistent at both the view level and the sample level, as illustrated by the toy examples in Appendix~\ref{app:toy_examples}. We analyze both levels of consistency on ALOI, ACM, and BRCA. We compare \method with two unstructured multi-view GCNs that keep view-specific prediction heads without edge-level objectives: MV-GCN-Mean, which averages the view-specific label distributions, and MV-GCN-Attn, which fuses representations by attention and predicts from a consensus head.

\paragraph{View-level consistency.}
For a test node $i\in\mathcal{V}_{\mathrm{test}}$ and a view $v$, let $\hat{y}_i^{(v)}=\arg\max_{a}q_i^{(v)}(a)$ be the view-specific prediction (for the baselines, the argmax of the view-specific predictive distribution), and let $\hat{y}_i$ be the final prediction ($\arg\max_{c}q_i^z(c)$ for \method). Over all ordered view pairs $\mathcal{P}=\{(i,v,u)\mid i\in\mathcal{V}_{\mathrm{test}},\ v\neq u\}$, we split the predictions into disagreement ($D$), correct agreement ($\mathrm{CC}$), and wrong agreement ($\mathrm{WW}$), whose shares sum to $100\%$:
\begin{equation}
	\begin{gathered}
		D = \frac{100}{|\mathcal{P}|}\!\sum_{(i,v,u)\in\mathcal{P}}\!\mathbb{I}\!\left\{\hat{y}_i^{(v)} \neq \hat{y}_i^{(u)}\right\}, \qquad
		\mathrm{CC} = \frac{100}{|\mathcal{P}|}\!\sum_{(i,v,u)\in\mathcal{P}}\!\mathbb{I}\!\left\{\hat{y}_i^{(v)} = \hat{y}_i^{(u)} = y_i^*\right\}, \\
		\mathrm{WW} = \frac{100}{|\mathcal{P}|}\!\sum_{(i,v,u)\in\mathcal{P}}\!\mathbb{I}\!\left\{\hat{y}_i^{(v)} = \hat{y}_i^{(u)} \neq y_i^*\right\}.
	\end{gathered}
\end{equation}
$\mathrm{CC}$ and $\mathrm{WW}$ separate consensus on the true label from shared errors.

\paragraph{Sample-level consistency.}
We compare the final predictions of neighboring test samples on the undirected test--test intra-view edges $E_{\mathrm{test}}^{(v)}=\{\{i,j\}\mid(i,j)\in E^{(v)},\ i,j\in\mathcal{V}_{\mathrm{test}},\ i\neq j\}$. The false-separation rate $\mathrm{FS}$ is the share of same-class neighbors that receive different labels, and the false-merging rate $\mathrm{FM}$ is the share of different-class neighbors that receive the same label, both averaged over views:
\begin{equation}
	\begin{aligned}
		\mathrm{FS} &= \frac{100}{V}\sum_{v=1}^{V}
		\frac{\sum_{\{i,j\}\in E_{\mathrm{test}}^{(v)}} \mathbb{I}\{\hat{y}_i \neq \hat{y}_j,\, y_i^* = y_j^*\}}
		{\sum_{\{i,j\}\in E_{\mathrm{test}}^{(v)}} \mathbb{I}\{y_i^* = y_j^*\}}, \\
		\mathrm{FM} &= \frac{100}{V}\sum_{v=1}^{V}
		\frac{\sum_{\{i,j\}\in E_{\mathrm{test}}^{(v)}} \mathbb{I}\{\hat{y}_i = \hat{y}_j,\, y_i^* \neq y_j^*\}}
		{\sum_{\{i,j\}\in E_{\mathrm{test}}^{(v)}} \mathbb{I}\{y_i^* \neq y_j^*\}}.
	\end{aligned}
\end{equation}

\begin{table*}[t]
	\centering
	\caption{Output consistency on ALOI, ACM, and BRCA (mean\% $\pm$ std\%). View-level metrics partition all ordered view pairs of test nodes, and sample-level metrics are computed on test--test intra-view edges. The best result for each metric is in bold.}
	\label{tab:app_output_consistency}
	\small
	\setlength{\tabcolsep}{5pt}
	\renewcommand{\arraystretch}{1.15}
	\begin{tabular}{ll|ccc|cc}
		\toprule
		\multirow{2}{*}{Dataset} & \multirow{2}{*}{Method} & \multicolumn{3}{c|}{View-level} & \multicolumn{2}{c}{Sample-level} \\
		& & $D\downarrow$ & $\mathrm{CC}\uparrow$ & $\mathrm{WW}\downarrow$ & $\mathrm{FS}\downarrow$ & $\mathrm{FM}\downarrow$ \\
		\midrule
		\multirow{3}{*}{ALOI}
		& MV-GCN-Mean & 14.44\std{2.57} & 85.15\std{2.57} & 0.41\std{0.02} & \textbf{1.06\std{0.10}} & 10.46\std{1.88} \\
		& MV-GCN-Attn & 12.48\std{0.07} & 87.12\std{0.05} & \textbf{0.39\std{0.06}} & 1.90\std{0.75} & 9.42\std{3.02} \\
		& \method     & \textbf{2.19\std{0.62}}  & \textbf{97.13\std{0.75}} & 0.67\std{0.18} & 1.27\std{0.43} & \textbf{7.67\std{3.11}} \\
		\midrule
		\multirow{3}{*}{ACM}
		& MV-GCN-Mean & 34.44\std{1.34} & 61.69\std{1.42} & 3.88\std{0.08} & \textbf{9.88\std{0.30}} & 29.49\std{0.59} \\
		& MV-GCN-Attn & 36.03\std{1.36} & 60.86\std{1.43} & \textbf{3.10\std{0.39}} & 16.07\std{0.88} & 31.33\std{2.48} \\
		& \method     & \textbf{8.98\std{4.63}}  & \textbf{85.82\std{3.90}} & 5.20\std{0.74} & 9.89\std{0.79} & \textbf{28.15\std{0.66}} \\
		\midrule
		\multirow{3}{*}{BRCA}
		& MV-GCN-Mean & 43.66\std{4.69} & 49.47\std{3.96} & \textbf{6.87\std{1.51}} & 15.33\std{2.30} & 41.78\std{0.75} \\
		& MV-GCN-Attn & 36.97\std{2.15} & 55.91\std{1.51} & 7.12\std{0.66} & \textbf{11.38\std{0.87}} & \textbf{32.55\std{1.22}} \\
		& \method     & \textbf{23.80\std{17.79}} & \textbf{68.27\std{15.44}} & 7.93\std{2.43} & 11.56\std{3.47} & 32.75\std{3.21} \\
		\bottomrule
	\end{tabular}
\end{table*}

\paragraph{Results.}
As shown in Table~\ref{tab:app_output_consistency}, at the view level, \method lowers $D$ by $10.3$--$27.1$ points relative to both baselines on every dataset, and most of the reduced disagreement becomes correct agreement: $\mathrm{CC}$ rises by $10.0$--$25.0$ points, while $\mathrm{WW}$ increases by at most $2.1$ points. At the sample level, \method attains the lowest $\mathrm{FM}$ on ALOI and ACM and reduces both $\mathrm{FS}$ and $\mathrm{FM}$ relative to MV-GCN-Mean on BRCA. These results show that modeling output dependencies improves view-level consistency while respecting class boundaries at the sample level.

\subsection{Performance under Class Imbalance}
\label{app:perclass_brca}

We analyze the performance of \method under class imbalance on BRCA. Its four PAM50 subtypes differ markedly in size: LumA accounts for nearly half of the samples, whereas LumB, Basal, and Her2 are underrepresented (Table~\ref{tab:app_brca_perclass}). Because \method encourages consensus across views and neighboring samples, this setting shows how its gains are distributed between the majority and the minority subtypes. We compare \method with MV-GCN-Mean using the same backbone.

\begin{table}[t]
	\centering
	\caption{Per-class F1 (mean\% $\pm$ std\%) on BRCA. Train / Test give the number of samples of each subtype, and $\Delta\mathrm{F1}$ is the gain of \method in points. The better result in each row is in bold.}
	\label{tab:app_brca_perclass}
	\small
	\setlength{\tabcolsep}{6.5pt}
	\renewcommand{\arraystretch}{1.15}
	\begin{tabular}{lc|cc|c}
		\toprule
		Subtype & Train / Test & MV-GCN-Mean & \method & $\Delta\mathrm{F1}$ \\
		\midrule
		LumA  & 25 / 198 & 85.19\std{1.96} & \textbf{89.02\std{2.01}} & $+3.83$ \\
		LumB  & 10 / 78  & 57.06\std{5.40} & \textbf{66.29\std{3.83}} & $+9.23$ \\
		Basal & 11 / 90  & 91.08\std{1.91} & \textbf{95.94\std{0.84}} & $+4.86$ \\
		Her2  &  5 / 43  & 78.71\std{5.03} & \textbf{79.68\std{7.70}} & $+0.97$ \\
		\midrule
		Macro-F1 & 51 / 409 & 78.01\std{1.56} & \textbf{82.73\std{3.54}} & $+4.72$ \\
		\bottomrule
	\end{tabular}
\end{table}

\begin{figure}[t]
	\centering
	\includegraphics[width=0.96\linewidth]{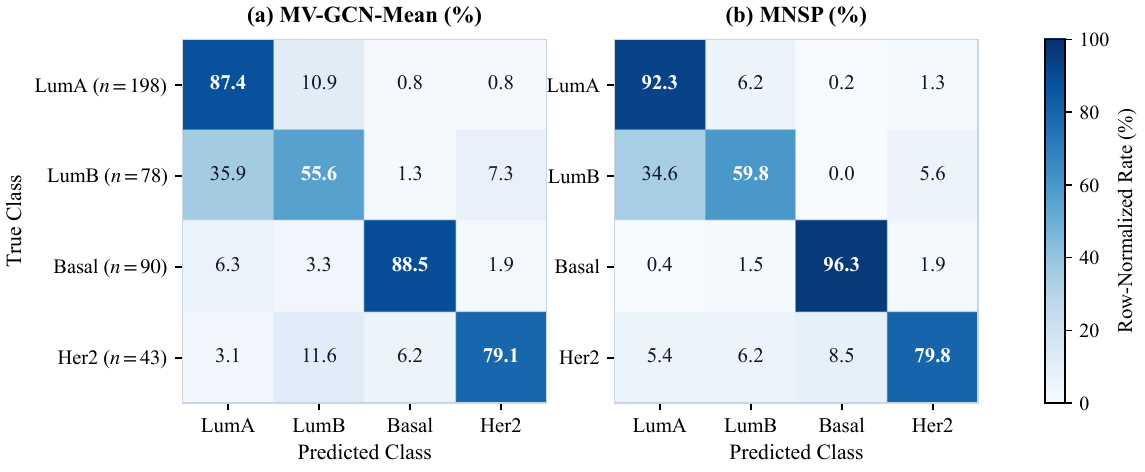}
	\caption{Row-normalized confusion matrices (\%) on BRCA, averaged over runs. Rows are true subtypes and columns are predicted subtypes.}
	\label{fig:app_brca_cm}
\end{figure}

\paragraph{Results.}
\method improves the mean F1 of all four subtypes and raises Macro-F1 by $4.72$ points (Table~\ref{tab:app_brca_perclass}). The two largest gains occur on the minority subtypes LumB ($+9.23$) and Basal ($+4.86$), and the rarest subtype, Her2, also improves ($+0.97$). The confusion matrices in Figure~\ref{fig:app_brca_cm} show fewer Basal samples predicted as LumA ($6.3\%\to0.4\%$) and fewer LumA samples predicted as LumB ($10.9\%\to6.2\%$), together with a higher recall for every subtype. LumB remains the most challenging subtype, with about one third of its samples predicted as LumA. Together with the consistency gains on BRCA in Appendix~\ref{app:real_output_consistency}, these results indicate that, under class imbalance, \method improves view-level consistency without sacrificing the minority subtypes.

\subsection{Additional Ablation Results}
\label{app:additional_ablation}

\begin{figure*}[h]
	\centering
	\includegraphics[width=1\linewidth]{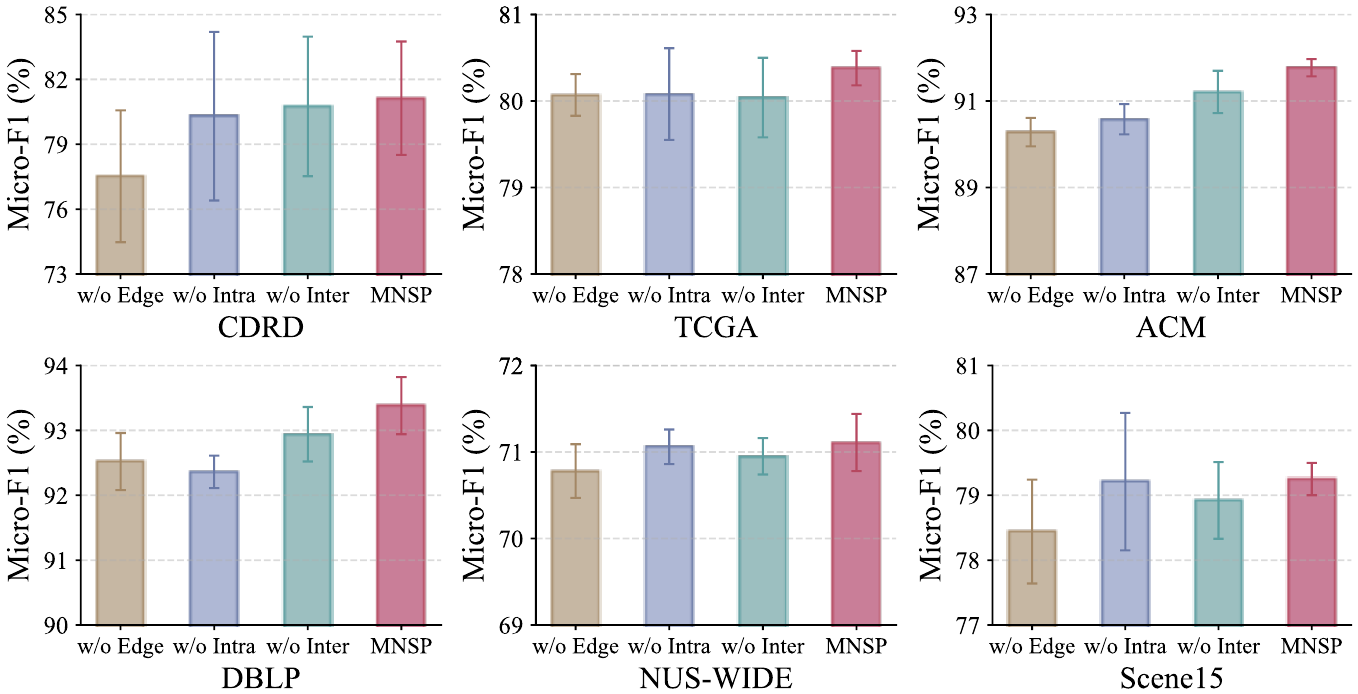}
	\caption{Additional ablation results on representative datasets.}
	\label{fig:additional_ablation}
\end{figure*}

Figure~\ref{fig:additional_ablation} presents additional ablation results on representative datasets spanning multi-omics cancer subtyping, heterogeneous graph node classification, and conventional multi-view classification. We compare the complete \method with variants that remove the intra-view objective ({w/o Intra}), the inter-view objective ({w/o Inter}), or both edge objectives ({w/o Edge}). The complete model achieves the highest mean Micro-F1 on all of these datasets and generally exhibits lower variability across runs. Removing the intra-view objective causes particularly clear degradation on CDRD, ACM, and DBLP, demonstrating the importance of modeling structural dependencies among samples within each view. By contrast, removing the inter-view objective produces more evident declines on NUS-WIDE and Scene15, highlighting the benefit of coordinating view-specific predictions. Eliminating both objectives generally results in the weakest performance, with especially pronounced drops on CDRD, ACM, and Scene15. These results confirm that intra- and inter-view dependencies capture complementary structural information and that their joint modeling is essential for reliable multi-view prediction.

\subsection{Edge-Level Coupling Analysis}
\label{app:edge_loss_role}

The edge-level objectives $\mathcal{L}_{\mathrm{intra}}$ and $\mathcal{L}_{\mathrm{inter}}$ train the encoder shared by all prediction heads, and the ablations in the main text and in Appendix~\ref{app:additional_ablation} show that both contribute to performance. Here we examine what the edge heads learn, namely whether the ego-net tables capture label couplings beyond their endpoint marginals.

\paragraph{Metrics.}
For a test node $i\in\mathcal{V}_{\mathrm{test}}$ and a view $v$, let $q_{iz}^{(v)}$ be the trained table of the ego-net edge $(y_i^{(v)},z_i)$, and let
\begin{equation}
	\begin{gathered}
		q_{iz}^{(v),\mathrm{ind}}(a,c) = \bar{q}_i^{(v)}(a)\,\bar{q}_i^{z,(v)}(c), \\
		\bar{q}_i^{(v)}(a) = \sum_{c\in\mathcal{Y}} q_{iz}^{(v)}(a,c), \qquad
		\bar{q}_i^{z,(v)}(c) = \sum_{a\in\mathcal{Y}} q_{iz}^{(v)}(a,c),
	\end{gathered}
\end{equation}
be the product of its own marginals. The two tables have the same endpoint marginals, so the difference between their joint negative log-likelihoods (NLL) on the true label pair isolates the contribution of the coupling:
\begin{equation}
	\begin{aligned}
		\mathrm{NLL}(q_{iz}) &= -\frac{1}{V|\mathcal{V}_{\mathrm{test}}|} \sum_{v=1}^{V} \sum_{i\in\mathcal{V}_{\mathrm{test}}} \log q_{iz}^{(v)}(y_i^*, y_i^*), \\
		\mathrm{NLL}(q_{iz}^{\mathrm{ind}}) &= -\frac{1}{V|\mathcal{V}_{\mathrm{test}}|} \sum_{v=1}^{V} \sum_{i\in\mathcal{V}_{\mathrm{test}}} \log q_{iz}^{(v),\mathrm{ind}}(y_i^*, y_i^*).
	\end{aligned}
\end{equation}
We report $\Delta_{\mathrm{NLL}} = \mathrm{NLL}(q_{iz}^{\mathrm{ind}}) - \mathrm{NLL}(q_{iz})$, the relative reduction $\mathrm{Red.} = 100\,\Delta_{\mathrm{NLL}} / \mathrm{NLL}(q_{iz}^{\mathrm{ind}})$, the mean mutual information $\mathrm{MI}$ of the tables, i.e., the mean of $\mathrm{KL}(q_{iz}^{(v)} \,\|\, q_{iz}^{(v),\mathrm{ind}})$ over test ego-net edges, and $\mathrm{Pos.}$, the share of test ego-net edges on which $q_{iz}^{(v)}$ assigns a higher probability to $(y_i^*, y_i^*)$ than $q_{iz}^{(v),\mathrm{ind}}$.

\begin{table}[t]
	\centering
	\caption{Edge-level coupling of the trained ego-net tables. $q_{iz}$ is the trained table and $q_{iz}^{\mathrm{ind}}$ the product of its marginals; both have the same endpoint marginals. The lower NLL is in bold.}
	\label{tab:app_edge_joint_nll}
	\small
	\setlength{\tabcolsep}{6pt}
	\renewcommand{\arraystretch}{1.12}
	\begin{tabular}{l|cc|cccc}
		\toprule
		Dataset & $\mathrm{NLL}(q_{iz})\downarrow$ & $\mathrm{NLL}(q_{iz}^{\mathrm{ind}})\downarrow$ & $\Delta_{\mathrm{NLL}}\uparrow$ & Red.\ (\%) $\uparrow$ & $\mathrm{MI}$ & Pos.\ (\%) $\uparrow$ \\
		\midrule
		ALOI     & \textbf{0.1282} & 0.2210 & $+0.0928$ & 42.0 & 0.1789 & 100.0 \\
		COIL     & \textbf{0.3017} & 0.5089 & $+0.2072$ & 40.7 & 0.2654 & 100.0 \\
		NUS-WIDE & \textbf{1.2139} & 1.9057 & $+0.6918$ & 36.3 & 0.3688 &  99.7 \\
		Scene15  & \textbf{1.2348} & 1.9678 & $+0.7330$ & 37.2 & 0.4038 &  99.7 \\
		YouTube  & \textbf{1.6883} & 2.3814 & $+0.6931$ & 29.1 & 0.3683 &  98.4 \\
		\midrule
		ACM      & \textbf{0.5340} & 0.8511 & $+0.3171$ & 37.3 & 0.1031 &  99.2 \\
		AMiner   & \textbf{0.5934} & 0.9139 & $+0.3205$ & 35.1 & 0.1458 & 100.0 \\
		DBLP     & \textbf{0.3841} & 0.7141 & $+0.3300$ & 46.2 & 0.0905 &  99.9 \\
		FreeBase & \textbf{1.3637} & 2.3456 & $+0.9819$ & 41.9 & 0.2694 &  99.9 \\
		Yelp     & \textbf{0.7154} & 1.1633 & $+0.4479$ & 38.5 & 0.1565 & 100.0 \\
		\midrule
		BRCA     & \textbf{0.6878} & 1.1372 & $+0.4493$ & 39.5 & 0.1858 &  99.7 \\
		CDRD     & \textbf{0.6451} & 1.0160 & $+0.3709$ & 36.5 & 0.0656 &  97.5 \\
		GBMLGG   & \textbf{3.1179} & 4.5669 & $+1.4490$ & 31.7 & 0.1888 &  95.2 \\
		TCGA     & \textbf{1.3020} & 1.9755 & $+0.6735$ & 34.1 & 0.3632 &  99.3 \\
		UCEC     & \textbf{1.1954} & 1.8519 & $+0.6565$ & 35.5 & 0.1222 &  98.9 \\
		\bottomrule
	\end{tabular}
\end{table}

\paragraph{Results.}
On every benchmark, the trained ego-net tables reduce the edge-level NLL by $29.1\%$--$46.2\%$ relative to the products of their marginals and assign a higher probability to the true pair on $95.2\%$--$100\%$ of the test ego-net edges (Table~\ref{tab:app_edge_joint_nll}). The coupling persists after calibration, where the ego-net tables reduce the NLL by $11.1\%$--$35.9\%$. Hence the ego-net heads, which share their encoder with the consensus head, capture cross-view label dependencies beyond those implied by their marginals. The intra-view tables show no such gain on most benchmarks, indicating that the intra-view objective contributes mainly through the shared representations.

\subsection{Additional Cross-Architecture Results}

Table~\ref{tab:backbone_results_all} evaluates the compatibility of our framework with MLP, GCN, GAT, and Transformer backbones across three application scenarios. Overall, the method maintains competitive performance across different architectures, while the optimal backbone varies with the dataset. For multi-omics cancer subtyping, the Transformer variant achieves the best result on most metrics, whereas GAT performs best on BRCA and the CDRD Macro-F1 metric. On heterogeneous graphs, GCN is particularly effective, attaining the highest score on most metrics; GAT and Transformer achieve the best Macro-F1 scores on AMiner and FreeBase, respectively. For conventional multi-view classification, Transformer performs best on ALOI, NUS-WIDE, and YouTube, while GCN and GAT lead on COIL and Scene15, respectively. Although the MLP variant is generally less competitive, its results confirm that the proposed formulation is also compatible with non-relational encoders. These findings indicate that our structured prediction framework is not tied to a specific backbone and can flexibly exploit the inductive biases of different architectures, with graph-aware backbones providing additional benefits when relational structure is informative.

\begin{table*}[h]
	\centering
	\caption{Additional results of different backbone variants (mean\% $\pm$ std\%).
		Best and second-best results are highlighted in red and blue, respectively.}
	\label{tab:backbone_results_all}
	\small
	\setlength{\tabcolsep}{2pt}
	\renewcommand{\arraystretch}{1.15}

	\resizebox{\textwidth}{!}{
		\begin{tabular}{l|cc|cc|cc|cc|cc}
			\toprule
			\rowcolor{gray!15}
			\multicolumn{11}{l}{\textit{Multi-omics Cancer Subtyping}} \\
			\midrule
			\multirow{2}{*}{Variants}
			& \multicolumn{2}{c|}{BRCA}
			& \multicolumn{2}{c|}{CDRD}
			& \multicolumn{2}{c|}{GBMLGG}
			& \multicolumn{2}{c|}{TCGA}
			& \multicolumn{2}{c}{UCEC} \\
			& Macro-F1 & Micro-F1
			& Macro-F1 & Micro-F1
			& Macro-F1 & Micro-F1
			& Macro-F1 & Micro-F1
			& Macro-F1 & Micro-F1 \\
			\midrule

			MLP
			& 79.8\std{2.5} & 84.1\std{1.8}
			& \cellcolor{second}73.8\std{2.8} & 79.2\std{2.4}
			& 49.4\std{2.5} & 55.2\std{1.5}
			& 72.3\std{0.4} & 78.6\std{0.2}
			& 52.2\std{3.2} & 81.5\std{3.1} \\

			GCN
			& \cellcolor{second}80.6\std{3.9} & \cellcolor{second}84.4\std{2.9}
			& 67.9\std{7.4} & 78.2\std{5.4}
			& 49.9\std{3.1} & 56.4\std{2.5}
			& \cellcolor{second}74.0\std{1.5} & \cellcolor{best}\textbf{80.4\std{0.2}}
			& \cellcolor{second}54.5\std{2.1} & \cellcolor{second}83.0\std{0.8} \\

			GAT
			& \cellcolor{best}\textbf{80.9\std{1.8}} & \cellcolor{best}\textbf{84.8\std{1.4}}
			& \cellcolor{best}\textbf{74.7\std{2.6}} & \cellcolor{second}81.1\std{2.6}
			& \cellcolor{second}50.3\std{1.1} & \cellcolor{second}56.6\std{0.8}
			& 72.3\std{0.7} & 79.5\std{0.2}
			& 53.0\std{1.8} & 82.4\std{1.7} \\

			Trans
			& 79.9\std{2.6} & 83.7\std{1.9}
			& \cellcolor{second}73.8\std{3.1} & \cellcolor{best}\textbf{81.4\std{1.9}}
			& \cellcolor{best}\textbf{51.4\std{0.8}} & \cellcolor{best}\textbf{56.7\std{0.9}}
			& \cellcolor{best}\textbf{74.5\std{1.3}} & \cellcolor{second}80.1\std{0.7}
			& \cellcolor{best}\textbf{55.8\std{1.0}} & \cellcolor{best}\textbf{83.7\std{1.8}} \\

			\midrule
			\midrule
			\rowcolor{gray!15}
			\multicolumn{11}{l}{\textit{Heterogeneous Graph Node Classification}} \\
			\midrule
			\multirow{2}{*}{Variants}
			& \multicolumn{2}{c|}{ACM}
			& \multicolumn{2}{c|}{AMiner}
			& \multicolumn{2}{c|}{DBLP}
			& \multicolumn{2}{c|}{FreeBase}
			& \multicolumn{2}{c}{Yelp} \\
			& Macro-F1 & Micro-F1
			& Macro-F1 & Micro-F1
			& Macro-F1 & Micro-F1
			& Macro-F1 & Micro-F1
			& Macro-F1 & Micro-F1 \\
			\midrule

			MLP
			& 90.4\std{0.5} & 90.3\std{0.6}
			& 75.1\std{0.4} & 84.9\std{0.3}
			& 91.7\std{0.4} & 92.2\std{0.3}
			& 60.4\std{1.2} & 66.4\std{1.1}
			& 72.2\std{0.9} & 75.3\std{1.3} \\

			GCN
			& \cellcolor{best}\textbf{91.9\std{0.2}} & \cellcolor{best}\textbf{91.8\std{0.2}}
			& \cellcolor{second}76.4\std{0.4} & \cellcolor{best}\textbf{86.2\std{0.1}}
			& \cellcolor{best}\textbf{92.9\std{0.5}} & \cellcolor{best}\textbf{93.8\std{0.4}}
			& \cellcolor{second}61.1\std{0.6} & \cellcolor{best}\textbf{68.8\std{0.5}}
			& \cellcolor{best}\textbf{81.3\std{4.7}} & \cellcolor{best}\textbf{82.9\std{3.2}} \\

			GAT
			& \cellcolor{second}91.2\std{0.2} & \cellcolor{second}91.1\std{0.2}
			& \cellcolor{best}\textbf{77.0\std{0.6}} & \cellcolor{second}86.1\std{0.1}
			& \cellcolor{second}92.0\std{0.4} & \cellcolor{second}92.6\std{0.4}
			& 60.8\std{0.6} & 66.8\std{0.5}
			& \cellcolor{second}80.2\std{5.3} & \cellcolor{second}82.1\std{3.7} \\

			Trans
			& 90.7\std{0.9} & 90.6\std{0.9}
			& 75.9\std{1.0} & 85.4\std{0.5}
			& \cellcolor{second}92.0\std{0.4} & 92.5\std{0.4}
			& \cellcolor{best}\textbf{62.0\std{0.7}} & \cellcolor{second}67.3\std{0.5}
			& 74.2\std{1.1} & 78.0\std{0.9} \\

			\midrule
			\midrule
			\rowcolor{gray!15}
			\multicolumn{11}{l}{\textit{Multi-view Classification}} \\
			\midrule
			\multirow{2}{*}{Variants}
			& \multicolumn{2}{c|}{ALOI}
			& \multicolumn{2}{c|}{COIL}
			& \multicolumn{2}{c|}{NUS-WIDE}
			& \multicolumn{2}{c|}{Scene15}
			& \multicolumn{2}{c}{YouTube} \\
			& Macro-F1 & Micro-F1
			& Macro-F1 & Micro-F1
			& Macro-F1 & Micro-F1
			& Macro-F1 & Micro-F1
			& Macro-F1 & Micro-F1 \\
			\midrule

			MLP
			& 97.4\std{0.3} & 97.4\std{0.4}
			& 87.8\std{1.4} & 88.0\std{1.3}
			& 70.1\std{0.4} & 70.5\std{0.4}
			& 70.7\std{1.7} & 72.2\std{1.6}
			& 62.5\std{2.4} & 62.6\std{2.3} \\

			GCN
			& 98.3\std{0.9} & 98.3\std{0.9}
			& \cellcolor{best}\textbf{94.9\std{1.9}} & \cellcolor{best}\textbf{95.0\std{1.9}}
			& \cellcolor{second}70.7\std{0.4} & \cellcolor{second}71.0\std{0.4}
			& 77.8\std{0.7} & 78.6\std{0.4}
			& 65.5\std{5.9} & 66.1\std{5.5} \\

			GAT
			& \cellcolor{second}98.4\std{1.1} & \cellcolor{second}98.4\std{1.1}
			& 92.9\std{1.9} & 92.9\std{1.9}
			& 69.8\std{0.2} & 70.2\std{0.2}
			& \cellcolor{best}\textbf{78.3\std{0.1}} & \cellcolor{best}\textbf{79.3\std{0.3}}
			& \cellcolor{second}70.1\std{1.1} & \cellcolor{second}70.5\std{1.1} \\

			Trans
			& \cellcolor{best}\textbf{98.8\std{0.3}} & \cellcolor{best}\textbf{98.8\std{0.3}}
			& \cellcolor{second}94.4\std{0.8} & \cellcolor{second}94.5\std{0.8}
			& \cellcolor{best}\textbf{70.8\std{0.3}} & \cellcolor{best}\textbf{71.1\std{0.3}}
			& \cellcolor{second}78.1\std{0.3} & \cellcolor{second}79.1\std{0.3}
			& \cellcolor{best}\textbf{77.8\std{0.3}} & \cellcolor{best}\textbf{78.1\std{0.3}} \\
			\bottomrule
		\end{tabular}
	}
\end{table*}

\subsection{Convergence Analysis}

\begin{figure*}[h]
	\centering
	\includegraphics[width=1\linewidth]{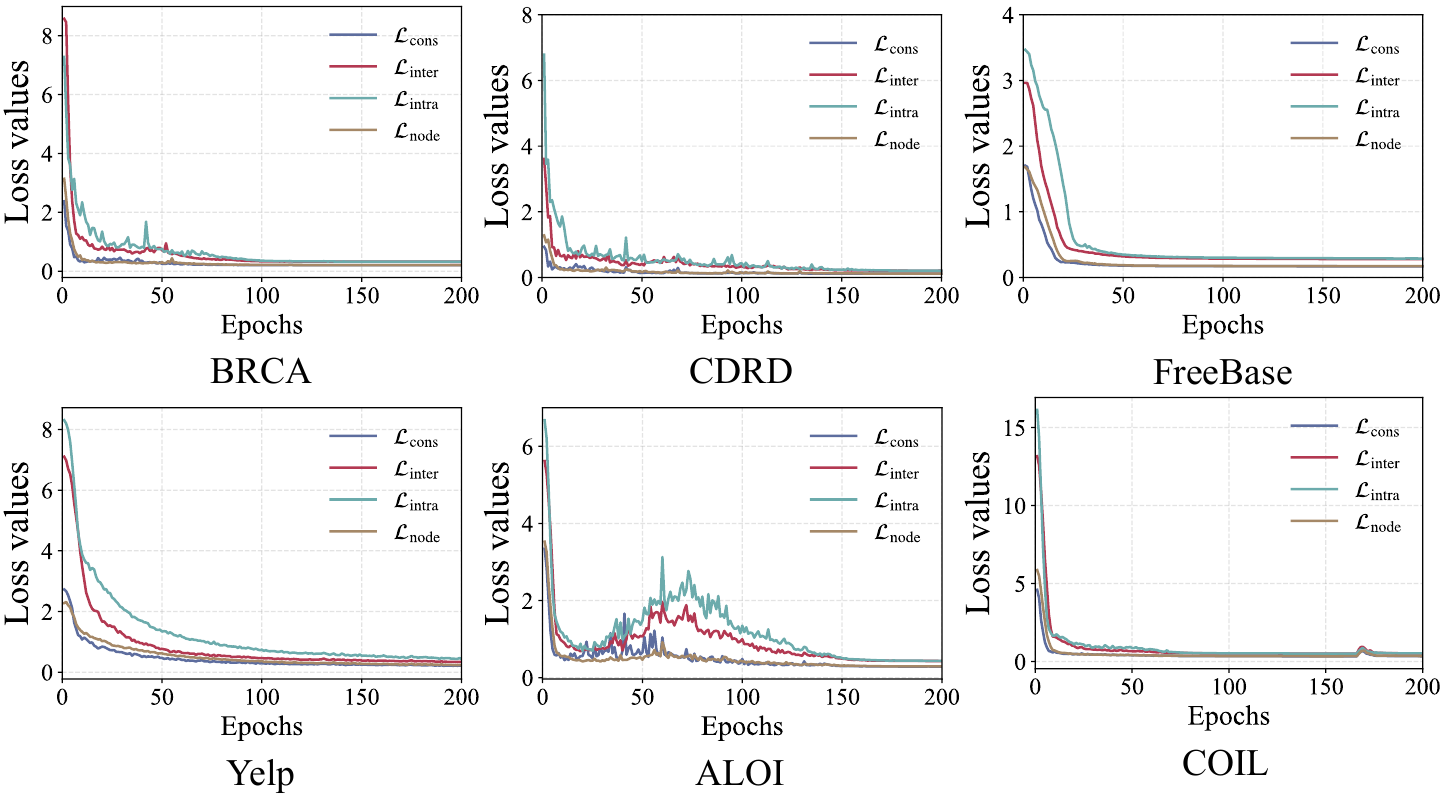}
	\caption{Convergence curves of the four proxy
		objectives on representative datasets.}
	\label{fig:convergence}
\end{figure*}

Figure~\ref{fig:convergence} reports the optimization trajectories of the four proxy objectives on representative datasets. Here, $\mathcal L_{\mathrm{cons}}$, $\mathcal L_{\mathrm{inter}}$, $\mathcal L_{\mathrm{intra}}$, and $\mathcal L_{\mathrm{node}}$ denote the consensus-node, inter-view edge, intra-view edge, and view-node losses, respectively. Despite substantial differences in their initial scales across datasets, all four losses decrease sharply during the first few training epochs. The node-level objectives generally stabilize faster, whereas the two edge-based objectives decrease more gradually because they model pairwise structural interactions. FreeBase and Yelp exhibit particularly smooth optimization trajectories, while BRCA and CDRD show only moderate early-stage fluctuations. ALOI displays a temporary increase in the edge losses during the intermediate stage, and COIL exhibits an isolated late-stage spike; in both cases, the losses subsequently resume decreasing and converge to stable values. By the end of training, all objectives reach low plateaus without sustained oscillation or divergence. These results demonstrate that the four coupled proxy objectives can be jointly optimized reliably across diverse multi-view scenarios.

\subsection{Hyperparameter Sensitivity Analysis}

To model multi-view structural dependencies, we construct a view-specific graph for each view using the $k$-nearest-neighbor ($k$-NN) algorithm. The neighborhood size $k$ controls graph density: an overly small value may omit informative relationships, whereas an overly large value may introduce noisy or weakly related neighbors. We therefore evaluate the sensitivity of \method to $k\in\{5,10,15,20,25\}$ on representative datasets.

\begin{figure*}[h]
	\centering
	\includegraphics[width=1\linewidth]{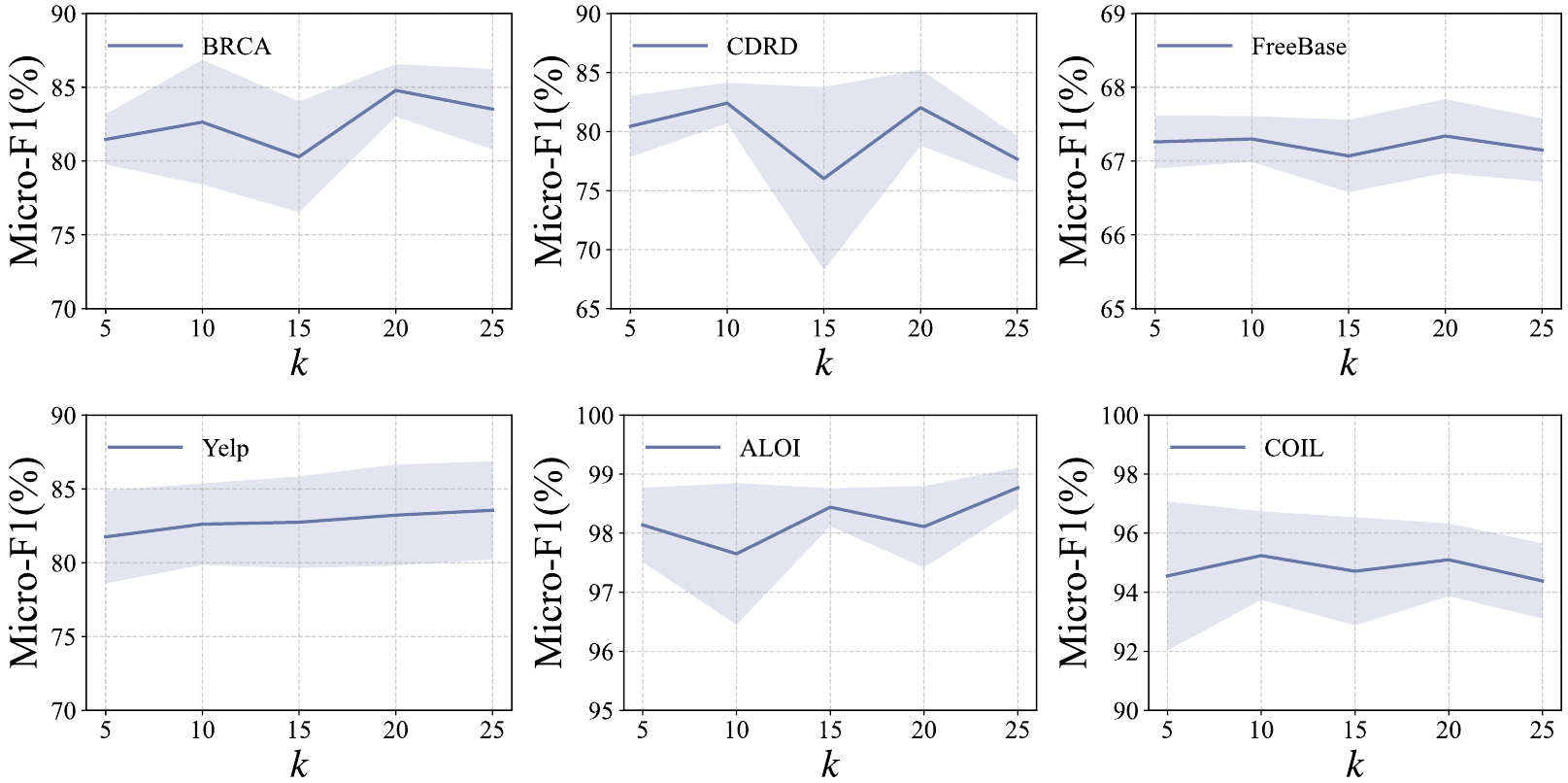}
	\caption{Sensitivity analysis with respect to the $k$-NN neighborhood size $k$ on representative datasets.}
	\label{fig:sensitivity}
\end{figure*}

As shown in Figure~\ref{fig:sensitivity}, \method remains relatively stable over a broad range of neighborhood sizes. FreeBase exhibits almost negligible variation, while the performance fluctuations on ALOI and COIL remain within approximately one percentage point. Yelp shows a mild upward trend as $k$ increases, suggesting that a denser neighborhood can provide useful structural context on this dataset. BRCA and CDRD are comparatively more sensitive and exhibit non-monotonic fluctuations, particularly at $k=15$; nevertheless, their performance recovers at larger values of $k$, with $k=20$ producing strong results on both datasets. No single neighborhood size is uniformly optimal, nor does increasing $k$ lead to consistent degradation. These findings indicate that \method is reasonably robust to graph sparsity, while selecting $k$ using the validation set remains beneficial for datasets with more heterogeneous neighborhood structures.

\FloatBarrier
\subsection{Scalability to Large Label Spaces}
\label{app:large_label_scalability}

Each edge head outputs a $|\mathcal{Y}|\times|\mathcal{Y}|$ table, so time and memory grow as $\mathcal{O}(|E||\mathcal{Y}|^2)$, as noted in the Limitations of the main text. The main benchmarks have at most $28$ classes (TCGA). To probe larger label spaces, we compare \method with MV-GCN-Mean on 100leaves ($|\mathcal{Y}|=100$) and Caltech101 ($|\mathcal{Y}|=102$, including the background class). We report the peak GPU memory during training and the training time per epoch.

\begin{table}[!htb]
	\centering
	\caption{Accuracy and training cost on multi-view benchmarks with large label spaces. Memory is the peak GPU memory during training, and time is measured per training epoch. The best ACC and Macro-F1 are in bold.}
	\label{tab:app_large_label_scalability}
	\small
	\setlength{\tabcolsep}{4.5pt}
	\renewcommand{\arraystretch}{1.15}
	\begin{tabular}{lccc|l|cc|cc}
		\toprule
		Dataset & $N$ & $V$ & $|\mathcal{Y}|$ & Method & ACC (\%) & Macro-F1 (\%) & Memory (MB) & Time (s) \\
		\midrule
		\multirow{2}{*}{100leaves} & \multirow{2}{*}{1,600} & \multirow{2}{*}{3} & \multirow{2}{*}{100}
		& MV-GCN-Mean & 85.56 & 84.86 & 129 & 0.01 \\
		& & & & \method & \textbf{90.33} & \textbf{90.02} & 47,421 & 0.38 \\
		\midrule
		\multirow{2}{*}{Caltech101} & \multirow{2}{*}{9,144} & \multirow{2}{*}{6} & \multirow{2}{*}{102}
		& MV-GCN-Mean & 54.76 & 35.41 & 832 & 0.11 \\
		& & & & \method & \textbf{58.23} & \textbf{38.84} & 53,923 & 2.10 \\
		\bottomrule
	\end{tabular}
\end{table}

\paragraph{Results.}
\method improves ACC and Macro-F1 by $4.77$ and $5.16$ points on 100leaves and by $3.47$ and $3.43$ points on Caltech101 (Table~\ref{tab:app_large_label_scalability}), so structured output modeling remains beneficial with $100$ or more classes. The cost grows accordingly: peak memory increases from $129$\,MB to $47{,}421$\,MB on 100leaves and from $832$\,MB to $53{,}923$\,MB on Caltech101, and the time per epoch from $0.01$\,s to $0.38$\,s and from $0.11$\,s to $2.10$\,s. Reducing this quadratic cost is left to future work.

\FloatBarrier
\section{Related Work}
\label{app:related_work}

\subsection{Multi-view Learning}

Multi-view learning seeks to integrate heterogeneous yet complementary information from multiple views into unified representations for downstream prediction. Its central challenge lies in reconciling discrepancies in feature distributions, semantic content, and information quality across views while preserving their complementary structure. Early approaches estimate the contribution of each view through linear combination strategies \citep{tao2017scalable} or adaptive scalar weighting \citep{nie2017multi,huang2021embedding}. Another line of work reduces feature-space discrepancies by projecting different views into a shared latent space using linear transformations \citep{yang2019adaptive} or nonlinear subspace learning \citep{xie2018hyper}. These approaches establish a common representation space in which information from heterogeneous sources can be compared and integrated.

With the development of deep learning, multi-view methods have increasingly adopted nonlinear encoders and flexible fusion mechanisms. \citet{xu2020deep} combine shared parameters with view-specific encoders to capture cross-view commonality while preserving view-dependent characteristics. Subsequent studies improve fusion quality by estimating view reliability through evidential deep learning \citep{han2022trusted,han2022multimodal}, suppressing redundant information using sparsity constraints \citep{wang2021learning}, or progressively coordinating different views through multi-stage optimization \citep{xu2023progressive}. Collectively, these methods enhance representation alignment and information aggregation, but their primary focus remains on processing features and reconciling discrepancies in the input space.

\paragraph{Graph-based Multi-view Learning.}
Graph-based multi-view learning has recently attracted increasing attention because graphs provide a natural mechanism for representing relational structure among samples and views. Following the graph-based co-training framework of \citet{li2020co}, subsequent methods mainly focus on constructing or learning unified graph topologies from multiple views \citep{chen2023learnable,lu2024generative,chen2023joint}. These frameworks propagate information along learned relationships to integrate view-specific structures into a common representation. Further developments improve model interpretability \citep{wu2023interpretable} or introduce deeper propagation architectures to capture higher-order dependencies \citep{shi2025information}. More recent approaches employ global attention mechanisms to model fine-grained interactions among samples and views \citep{lu2024towards,lu2025where,Lai_Li_Wang_Wang_2026}.

Despite this progress, existing approaches primarily model relational dependencies within latent representations. Although graph-based message passing allows each representation to aggregate information from neighboring samples or complementary views, the resulting label distributions are typically optimized through factorized marginal objectives. Consequently, structural dependencies among output labels are not explicitly represented, and predictions for related samples or different views can remain mutually inconsistent. This distinction between relational representation learning and structured output modeling is central to our work.

\subsection{Structured Prediction}

Structured prediction aims to jointly predict interdependent output variables by explicitly modeling dependencies among their labels. This differs from conventional classification, which typically decomposes prediction into independent decisions. Structured SVMs constitute a representative large-margin framework \citep{tsochantaridis2005large,finley2008training,sarawagi2008accurate}. They directly optimize margins between structured label configurations but do not provide a normalized probabilistic model for predictive uncertainty. Conditional random fields provide a prominent probabilistic alternative \citep{lafferty2001conditional,peng2009conditional,do2010neural}. CRFs define a conditional distribution over structured outputs through a Markov network, where unary potentials capture local evidence and pairwise or higher-order potentials encode compatibility among output variables. Neural CRFs further parameterize these potentials with expressive neural networks while retaining explicit structured inference.

CRFs have been widely applied to semantic segmentation \citep{zhu2023ecrf,nair2023neural}, sequence labeling \citep{corro2025bregman}, joint information extraction \citep{jia2023modeling}, and graph-structured inference \citep{ren2026discrete,wang2025attention}. However, maximum-likelihood learning generally requires evaluating the partition function and computing model marginals. These operations become computationally expensive or intractable for large, densely connected, or loopy output graphs. Prior studies address this difficulty by reformulating learning as a maximin game \citep{sutton2012an}, optimizing tractable lower bounds of the likelihood \citep{sutton2009piecewise}, or replacing the original problem with a surrogate whose solution approximates the maximum-likelihood optimum \citep{wainwright2003tree,qu2021neural,jia2023modeling,liu2023structured,corro2025bregman}.
Our work follows the surrogate learning direction.

\end{document}